\documentclass[10pt,twocolumn,letterpaper]{article}

\usepackage[pagenumbers]{cvpr} 

\usepackage[T1]{fontenc}
\usepackage{cuted} 

\usepackage{currfile} 

\usepackage{caption} 
\renewcommand{\paragraph}[1]{\vspace{.5em}\noindent\textbf{#1}\hspace{1em}}

\usepackage{amsthm}
\usepackage{multirow}
\usepackage{colortbl}
\usepackage{algorithm}
\usepackage{algpseudocode}

\definecolor{vbbestbg}{RGB}{168,218,181}
\definecolor{vbsecondbg}{RGB}{226,242,230}
\definecolor{vbthirdbg}{RGB}{254,243,199}
\newcommand{\vbbest}[1]{\cellcolor{vbbestbg}\textbf{#1}}
\newcommand{\vbsecond}[1]{\cellcolor{vbsecondbg}\underline{#1}}
\newcommand{\vbthird}[1]{\cellcolor{vbthirdbg}#1}

\definecolor{rankone}{HTML}{0A327A}
\definecolor{ranktwo}{HTML}{2E58A3}
\definecolor{rankthree}{HTML}{537FCD}
\definecolor{rankother}{HTML}{7EA5EA}

\newcommand{\method}{$\pi^2$-Flow\xspace}
\newcommand{\piflow}{$\pi$-Flow\xspace}

\algrenewcommand\algorithmiccomment[1]{\hfill{\small\color{gray}$\triangleright$ #1}}

\definecolor{cvprblue}{rgb}{0.21,0.49,0.74}
\usepackage[pagebackref,breaklinks,colorlinks,allcolors=cvprblue]{hyperref}
\makeatletter
\providecommand{\theHALG@line}{}
\renewcommand{\theHALG@line}{\thealgorithm.\arabic{ALG@line}}
\makeatother

\title{\method: Analyzing and Improving $\pi$-Flow}

\author{Yong-Hyun Park\textsuperscript{1,2,$*$}\quad
Guande He\textsuperscript{2}\quad
Jiatao Gu\textsuperscript{1}\quad
Xun Huang\textsuperscript{2}\\[4pt]
\textsuperscript{1}University of Pennsylvania\quad
\textsuperscript{2}Roblox\\[-8pt]
}

\begin{document}
\maketitle
\begingroup
\renewcommand\thefootnote{$*$}
\footnotetext{This work was done during an internship at Roblox. Correspondence: \href{mailto:park19@engineering.upenn.edu}{\texttt{park19@engineering.upenn.edu}}.}
\addtocounter{footnote}{-1}
\endgroup

\begin{abstract}
Few-step distillation of diffusion models is widely performed with distribution matching distillation (DMD), which achieves high visual quality at the cost of sample diversity. Recently, \piflow has emerged as a promising alternative that preserves diversity by training a velocity policy to imitate the teacher along student-generated trajectories, yet it still lags behind DMD in visual quality, especially at 2 NFE. In this work, we show that this gap stems from \textbf{state-dependent teacher reliability}: while \piflow queries the teacher at student-generated states, a diffusion teacher is reliable only near its own trajectories, and errors accumulated over a long jump carry queries into regions where teacher supervision breaks down. Building on this analysis, we introduce \textbf{\method}, a progressive \piflow distillation framework that keeps supervision within reliable regions. To learn a strong 4-NFE model, \method trains the student with on-policy \piflow under a jump-length curriculum that gradually expands queries from short to long jumps. To avoid querying the teacher after long jumps at fewer steps, we further distill this 4-NFE model into a 1--2 NFE student by imitating the frozen 4-NFE policy along a small, fixed set of its trajectories. Across Qwen-Image and Wan2.1 (1.3B and 14B), \method outperforms prior \piflow-based methods and closes the quality gap with DMD at 4 and 2 NFE (1 NFE on Qwen-Image), while preserving higher overall sample diversity.\\[4pt]
\noindent\textbf{Project page:} \url{https://enkeejunior1.github.io/pi2-flow/}
\end{abstract}

\section{Introduction}
\label{sec:introduction}

\begin{figure*}[t]
\centering
\includegraphics[width=\textwidth]{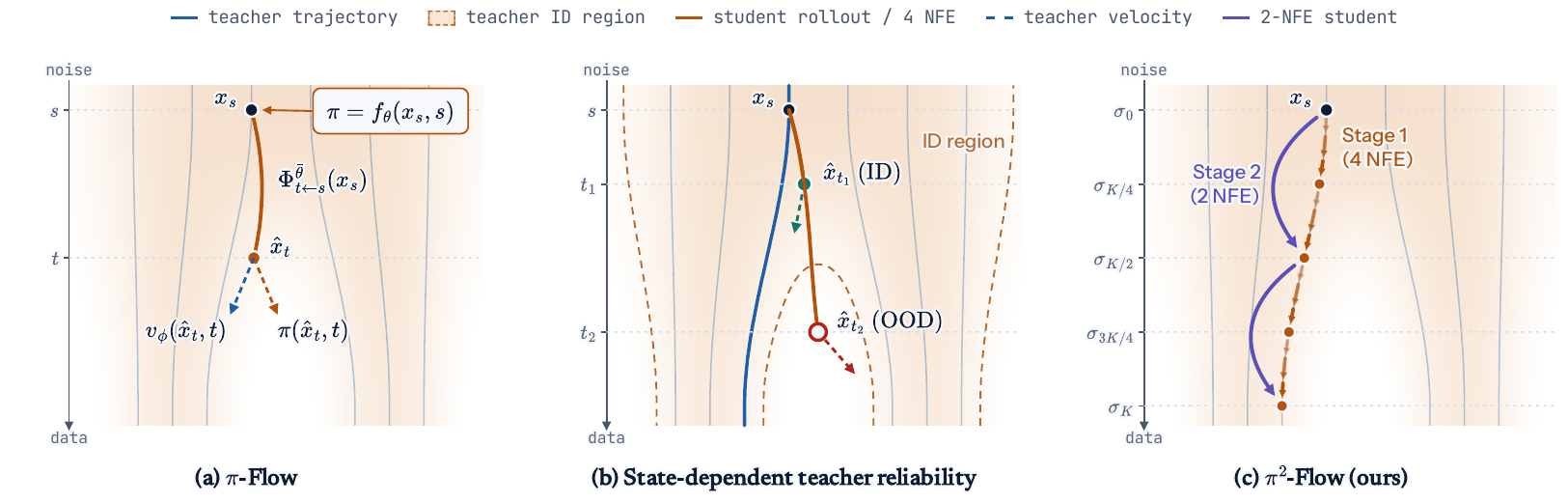}
\caption{\textbf{State-dependent teacher reliability.} (a)~\piflow predicts a policy $\pi$ at $x_s$, rolls it out to $\hat{x}_t$, and matches $\pi(\hat{x}_t,t)$ to the teacher velocity $v_\phi(\hat{x}_t,t)$. (b)~The teacher is reliable inside its in-distribution (ID) region (dashed boundary) but unreliable out of distribution (OOD). A short jump keeps $\hat{x}_{t_1}$ in the ID region, whereas a long jump carries $\hat{x}_{t_2}$ into the OOD region. (c)~\method first trains a 4-NFE model via a short-to-long jump curriculum in \piflow (Stage~1), and then distills it into a 2-NFE student by imitating the 4-NFE model along its own trajectories (Stage~2), avoiding teacher queries in OOD regions.}
\label{fig:teacher_reliability}
\end{figure*}

Diffusion models generate high-quality images and videos, but their iterative sampling process makes inference expensive \citep{wu2025qwen,ho2022video,blattmann2023stable,kong2024hunyuanvideo,wan2025wan,hacohen2024ltx}. Distillation reduces this cost by training a student to generate samples in only a few steps \citep{salimans2022progressive}. The challenge is to retain both the visual quality and the sample diversity of the original model as the number of function evaluations (NFE) decreases.

Existing distillation methods approach this challenge in two broad ways. Distribution matching distillation (DMD) optimizes the student's output distribution directly without requiring individual samples to follow the teacher's trajectories \citep{zhou2024score,yin2024one,yin2024improved}. While widely effective at scale \citep{yin2024improved,gu2026anyflow,zheng2026large,yin2025slow,huang2026self,zhu2026causal}, its mode-seeking objective often reduces sample diversity \citep{chen2026data,zhang2026codmd,duan2026uncertainty}. Flow-map distillation instead trains a student to reproduce the teacher's denoising trajectories in a few steps, naturally preserving sample diversity \citep{song2023consistency,kim2024consistency,boffi2026build,sabour2026align}. Standard flow-map objectives \citep{lu2025simplifying,geng2026mean,sabour2026align}, however, rely on Jacobian-vector products (JVPs), which become costly and unstable on large image and video backbones \citep{zheng2026large,shaul2026parallel,zhang2026simplifying}. Recently, \piflow made flow-map training scalable by parameterizing the flow map through a velocity policy trained without JVPs \citep{chen2026pi}, enabling practical few-step distillation across large image and video models \citep{chen2026pi,shaul2026parallel,zhang2026simplifying}.

Despite this progress, \piflow still lags behind DMD-based methods in generation quality, and this gap widens at 2 NFE (Tables~\ref{tab:t2i} and~\ref{tab:main}). Reducing the budget to two steps requires each step to take a long jump along the denoising trajectory, where \piflow falls well short of its 4-NFE quality (Section~\ref{sec:ablation}). This raises a central question: \textbf{why does \piflow struggle to learn long jumps?} 

In this paper, we trace this failure to the on-policy distillation of \piflow. To learn a jump along the denoising trajectory, a \piflow student first rolls out its own prediction to reach an intermediate state, and then queries the teacher at that student-generated state for velocity supervision (Figure~\ref{fig:teacher_reliability}a). This on-policy training assumes that the teacher can provide valid supervision at any state the student visits, as in standard imitation learning (DAgger) \citep{ross2011reduction,garrepalli2024ddil}. A diffusion teacher, however, is reliable only near its own trajectories and becomes unreliable when queried out of distribution (OOD). Because the student's prediction error accumulates over the jump, a short jump stays close to the teacher's trajectories, whereas a long jump carries the student state into OOD regions where teacher supervision breaks down (Figure~\ref{fig:teacher_reliability}b, Section~\ref{sec:analysis}). We refer to this issue as \emph{state-dependent teacher reliability}.

Building on this analysis, we propose \method (\textbf{p}rogress\textbf{i}ve \piflow), a two-stage distillation recipe that keeps supervision within reliable regions by first learning a 4-NFE model and then distilling it into a 1--2 NFE student (Figure~\ref{fig:teacher_reliability}c). In Stage~1 (4 NFE), \method trains the student with on-policy \piflow using a jump-length curriculum that gradually expands queries from short to long jumps, so that student queries stay in distribution throughout training. In Stage~2 (1--2 NFE), rather than learning long jumps directly from the velocity teacher, the student imitates the trajectories of the frozen 4-NFE model without querying the velocity teacher, in the spirit of progressive self-distillation (PSD) \citep{boffi2026build,frans2025one}. Because optimizing this trajectory distillation over fresh prompt--noise pairs at every step causes the loss to plateau early, we distill a compact, fixed set of 4-NFE trajectories with full-batch updates, which enables steady convergence and substantially improves 1--2 NFE quality. 

We evaluate \method on text-to-image generation with Qwen-Image \citep{wu2025qwen} and text-to-video generation with Wan2.1-1.3B and 14B \citep{wan2025wan}, spanning two distinct \piflow policy parameterizations \citep{shaul2026parallel,zhang2026simplifying}. Across tasks, model scales, and step budgets (4 and 2 NFE, and 1 NFE on Qwen-Image), \method outperforms prior \piflow-based methods on most benchmarks \citep{chen2026pi,shaul2026parallel,zhang2026simplifying} and closes the quality gap with DMD-based baselines \citep{yin2024improved,zheng2026large,gu2026anyflow}, achieving superior or comparable visual quality while preserving higher sample diversity. 

\section{Related Work}
\label{sec:related_work}

\paragraph{Distribution matching distillation}
Distribution matching distillation (DMD) \citep{zhou2024score,yin2024one,yin2024improved} minimizes a reverse-KL divergence between the student and teacher output distributions using the score difference between the frozen teacher and a fake score network trained on student samples. DMD has been widely adopted for few-step image and video generation, including large text-to-image models \citep{yin2024improved}, bidirectional video models \citep{zheng2026large,gu2026anyflow}, and autoregressive video models \citep{yin2025slow,huang2026self,zhu2026causal,shin2026motionstream}. Because reverse KL is mode-seeking, however, DMD reduces sample diversity \citep{chen2026data,zhang2026codmd,duan2026uncertainty,shaul2026parallel} and requires maintaining an auxiliary score network alongside the student \citep{bai2026optimizing}.

\paragraph{Flow maps and consistency distillation}
Consistency models \citep{song2023consistency,luo2023latent,wang2024phased,lu2025simplifying} and flow-map distillation \citep{kim2024consistency,boffi2026build,sabour2026align,zhou2026terminal} train a student to jump along the teacher's probability-flow ODE trajectories, preserving sample diversity without an auxiliary critic. Flow-map objectives fall into three families \citep{boffi2026build}: Eulerian self-distillation (ESD) \citep{lu2025simplifying,geng2026mean}, Lagrangian self-distillation (LSD) \citep{sabour2026align}, and progressive self-distillation (PSD) \citep{salimans2022progressive,frans2025one}. Standard ESD and LSD differentiate through the student map using Jacobian-vector products (JVPs), which are expensive on large image and video models. \piflow \citep{chen2026pi} eliminates JVPs in LSD by parameterizing the flow map through a velocity policy trained with on-policy distillation \citep{ross2011reduction}. Subsequent work simplifies this policy parameterization for large image and video models using either a training-only residual proxy (SMD) \citep{zhang2026simplifying} or a discrete-velocity policy (PDD) \citep{shaul2026parallel}. While \piflow is effective at 4 NFE, it learns long jumps poorly because its on-policy queries leave the teacher's reliable region. \method addresses this limitation by combining curriculum-guided on-policy \piflow at 4 NFE with PSD-style trajectory distillation for 1--2 NFE generation.

\section{Preliminaries}
\label{sec:preliminaries}

\paragraph{Flow matching}
We use the timestep $t\in[0,1]$ from clean data ($t=0$) to pure noise ($t=1$) throughout. Flow matching \citep{lipman2022flow,liu2022flow} perturbs data $x_0\sim p_{\mathrm{data}}$ with Gaussian noise $x_1\sim\mathcal{N}(0,I)$ as $x_t=(1-t)x_0+tx_1$, and trains a velocity network by minimizing $\mathbb{E}_{x_0,x_1,t}\|v_\phi(x_t,t)-(x_1-x_0)\|_2^2$. Samples are generated by integrating the probability-flow ODE $dx_t=v_\phi(x_t,t)\,dt$ from $t=1$ to $t=0$. Throughout the paper, $v_\phi$ denotes the frozen guided teacher, which uses classifier-free guidance \citep{ho2022classifier} with optional skip-layer guidance \citep{hyung2025spatiotemporal} (for details, see Appendix~\ref{app:guidance}).

\paragraph{Flow-map distillation}
The teacher's flow map transports a state $x_s$ from timestep $s$ to a target timestep $t<s$ along the ODE trajectory $x_\tau$,
\begin{equation*}
    \Phi_{t\leftarrow s}(x_s)=x_s-\int_t^s v_\phi(x_\tau,\tau)\,d\tau .
\end{equation*}
Flow-map distillation trains a student map $\Phi^\theta_{t\leftarrow s}$ to approximate $\Phi_{t\leftarrow s}$ in a few steps. Lagrangian self-distillation (LSD) \citep{boffi2026build,sabour2026align} matches the target-time derivative of the student map to the teacher velocity at the transported state,
\begin{equation*}
    \mathcal{L}_{\mathrm{LSD}}
    =\mathbb{E}_{s>t,x_s}\Bigl\|\partial_t\Phi^\theta_{t\leftarrow s}(x_s)-v_\phi\bigl(\Phi^\theta_{t\leftarrow s}(x_s),t\bigr)\Bigr\|_2^2,
\end{equation*}
which requires a JVP for $\partial_t \Phi^\theta_{t\leftarrow s}$. Progressive self-distillation (PSD) \citep{boffi2026build,frans2025one} instead matches a long jump to the composition of two shorter jumps through an intermediate timestep $r\in(t,s)$,
\begin{equation}
    \mathcal{L}_{\mathrm{PSD}}
    =\mathbb{E}_{s,r,t,x_s}\Bigl\|\Phi^\theta_{t\leftarrow s}(x_s)-\Phi^{\bar\theta}_{t\leftarrow r}\bigl(\Phi^{\bar\theta}_{r\leftarrow s}(x_s)\bigr)\Bigr\|_2^2,
    \label{eq:psd}
\end{equation}
where $\bar\theta$ denotes $\theta$ with gradients stopped.

\paragraph{\piflow}
\piflow \citep{chen2026pi} parameterizes the student flow map through a velocity policy (Figure~\ref{fig:teacher_reliability}a). One evaluation of the student network at a source $(x_s,s)$ produces a policy $\pi=f_\theta(x_s,s)$, which defines the student trajectory
\begin{equation*}
    \Phi^\theta_{t\leftarrow s}(x_s)=x_s-\int_t^s\pi(x_\tau,\tau)\,d\tau .
\end{equation*}
Since $\partial_t\Phi^\theta_{t\leftarrow s}(x_s)=\pi(x_t,t)$, substituting this map into $\mathcal{L}_{\mathrm{LSD}}$ with a detached rollout $\hat{x}_t=\Phi^{\bar\theta}_{t\leftarrow s}(x_s)$ gives the \piflow loss
\begin{equation}
    \mathcal{L}_{\pi}
    =\mathbb{E}_{s,t,x_s}\bigl\|\pi(\hat{x}_t,t)-v_\phi\bigl(\Phi^{\bar\theta}_{t\leftarrow s}(x_s),t\bigr)\bigr\|_2^2,
    \label{eq:piflow_loss}
\end{equation}
which requires no JVP. As shown in Figure~\ref{fig:teacher_reliability}a, Eq.~\eqref{eq:piflow_loss} performs DAgger-style \emph{on-policy distillation} \citep{ross2011reduction,chen2026pi}, i.e., the student rolls out its own policy $\pi$ from $x_s$ to visit a state $\hat{x}_t$, queries the teacher velocity $v_\phi(\hat{x}_t,t)$ at that student-generated state, and updates $\pi(\hat{x}_t,t)$ to imitate the teacher there.

In practice, recent \piflow methods parameterize $\pi(x_\tau,\tau)=\pi(\tau)$ to depend only on time $\tau$ and not on the intermediate state $x_\tau$, so that the rollout $\Phi^\theta_{t\leftarrow s}(x_s)=x_s-\int_t^s\pi(\tau)\,d\tau$ can be evaluated in closed form from a single forward pass at $(x_s,s)$. We instantiate \method with two such parameterizations. For text-to-image generation, we adopt SMD \citep{zhang2026simplifying}, which adds a lightweight residual proxy during on-policy training and discards it at inference to take a single constant velocity per step. For text-to-video generation, we adopt the discrete-velocity (DV) policy of PDD \citep{shaul2026parallel}, which predicts velocities at discretized time steps and interpolates them linearly across each step. For detailed formulations, see Appendix~\ref{app:dv_policy}.

\section{Method}
\label{sec:method}

We first trace the failure of \piflow on long jumps to state-dependent teacher reliability at student queries (Section~\ref{sec:analysis}). Guided by this analysis, we then present \method, which learns a 4-NFE model through a jump-length curriculum (Section~\ref{sec:stage1}) and distills its trajectories into a 1--2 NFE student (Section~\ref{sec:stage2}).

\subsection{Analysis: State-Dependent Teacher Reliability}
\label{sec:analysis}

\begin{figure}[t]
\centering
\includegraphics[width=\linewidth]{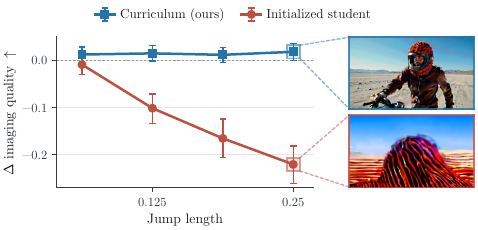}
\caption{\textbf{Teacher reliability across jump lengths.} The guided teacher completes generation from $\hat{x}_t$, reached by a single student jump from pure noise. For the initialized student (red), generation quality drops sharply as jump length increases and breaks down at long jumps ($0.25$, bottom right), whereas our curriculum student (blue) maintains quality without degradation (top right).}
\label{fig:sec41_continuation}
\end{figure}

\piflow queries the teacher at $\hat{x}_t$ (Eq.~\eqref{eq:piflow_loss}), a state produced by the student's own policy. In DAgger-style on-policy distillation, the expert is assumed to provide reliable supervision at any state the student visits, allowing the student to correct its own rollout errors \citep{ross2011reduction}. A diffusion teacher does not satisfy this assumption, as it is reliable near its own trajectories and can be unreliable far from them. Whether a teacher query provides valid supervision thus depends on where the student queries the teacher. We call this \emph{state-dependent teacher reliability} (Figure~\ref{fig:teacher_reliability}b).

Jump length makes this dependence severe. Because the student obtains $\hat{x}_t$ by integrating its policy $\pi$ over $[t,s]$, any discrepancy between $\pi$ and the teacher velocity $v_\phi$ accumulates over the interval, carrying $\hat{x}_t$ farther from the teacher's trajectories as the jump length $|s-t|$ increases. To test whether the teacher remains reliable at these queries, we examine the videos produced when the guided teacher continues generation from the student's query state $\hat{x}_t$ across increasing jump lengths (Figure~\ref{fig:sec41_continuation}; for setup details, see Appendix~\ref{app:teacher_reliability}). Starting from pure noise ($s=1$), the student takes a single jump to $t$, and the guided teacher integrates the remaining interval $[0,t]$ from $\hat{x}_t$, which we compare against the teacher's reference trajectory. For the initialized student, continuation quality drops sharply as the jump length $|s-t|$ increases (Figure~\ref{fig:sec41_continuation}, red), with a short jump causing almost no degradation and a long jump causing severe breakdown (Figure~\ref{fig:sec41_continuation}, bottom right). Once a long jump early in training pushes $\hat{x}_t$ this far off the reference trajectory, the teacher cannot recover a clean video from $\hat{x}_t$, so matching $v_\phi(\hat{x}_t,t)$ there supervises the student with an unreliable target. 

\begin{figure}[t]
\centering
\includegraphics[width=\linewidth]{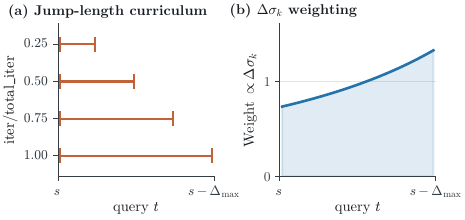}
\caption{\textbf{Stage~1 jump-length curriculum and $\Delta\sigma$ action weighting within a segment.} (a)~The maximum jump length from the segment start $s$ expands proportionally to $\mathrm{iter}/\mathrm{total\_iter}$. (b)~Under the shifted noise schedule, the step size $\Delta\sigma_k$ grows toward the clean end of the segment, assigning greater weight to long jumps.}
\label{fig:stage1_curriculum_dsigma}
\end{figure}

\paragraph{Design principle}
This analysis yields a clear principle for on-policy distillation: \textbf{keep the student's queries $\hat{x}_t$ near the teacher's trajectories, where the teacher is reliable.} In Stage~1 (4 NFE), we follow this principle directly during on-policy \piflow by starting from short jumps and gradually expanding to full-segment jumps via a curriculum (Section~\ref{sec:stage1}). As shown in Figure~\ref{fig:sec41_continuation} (blue, top right), this keeps $\hat{x}_t$ within the teacher's reliable region throughout the 4-NFE segment. When the step budget is reduced to 1--2 NFE (Stage~2), however, each step must span an even longer jump, where direct on-policy \piflow still degrades (Section~\ref{sec:ablation}). Instead of querying the teacher after such long jumps, Stage~2 therefore distills the learned 4-NFE model into a 1--2 NFE student via progressive self-distillation (Section~\ref{sec:stage2}).

\subsection{Stage 1: Learning a 4-NFE Policy}
\label{sec:stage1}

\begin{figure}[t]
\centering
\includegraphics[width=\linewidth]{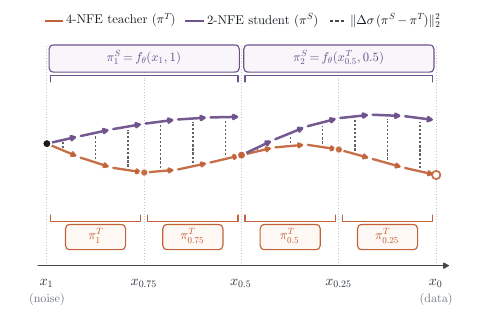}
\caption{\textbf{Stage~2 trajectory distillation to 2 NFE.} The frozen 4-NFE model from Stage~1 (orange) is rolled out from initial noise across four steps to produce an expert trajectory with target policy $\pi^T$. The 2-NFE student evaluates two policies ($\pi^S_1,\pi^S_2$, purple) at the initial noise and the midpoint and matches the target actions along the trajectory.}
\label{fig:stage2_dagger}
\end{figure}

Stage~1 trains a 4-NFE student with on-policy \piflow by combining a jump-length curriculum (Figure~\ref{fig:stage1_curriculum_dsigma}a) with $\Delta\sigma$ action weighting (Figure~\ref{fig:stage1_curriculum_dsigma}b) and guided initialization.

\paragraph{Jump-length curriculum}
Within each of the four segments, standard \piflow learns a jump $s\to t$ by sampling the jump length $|s-t|$ uniformly up to the full segment length $\Delta_{\max}$, immediately exposing the student to long jumps. Instead, at training step $\mathrm{iter}$ of $\mathrm{total\_iter}$, our curriculum bounds the maximum jump length by the training progress $\mathrm{iter}/\mathrm{total\_iter}$:
\begin{equation*}
    |s - t| \sim \mathcal{U}\Bigl(0,\,\frac{\mathrm{iter}}{\mathrm{total\_iter}}\Delta_{\max}\Bigr).
\end{equation*}
Early in training, the student only takes short jumps from $s$, keeping $\hat{x}_t$ close to the teacher's trajectories. As $\mathrm{iter}/\mathrm{total\_iter}$ approaches $1$, the sampling range gradually expands to the full segment, so long jumps are queried only after the policy has learned reliable predictions on short jumps (Figure~\ref{fig:stage1_curriculum_dsigma}a).

\paragraph{$\Delta\sigma$ action weighting}
While the curriculum keeps $\hat{x}_t$ in the teacher's reliable region, long jumps enter only later in training and are therefore sampled much less frequently than short jumps. To compensate for this imbalance, we weight each query $t\in[\sigma_{k+1},\sigma_k]$ by the teacher's step size $\Delta\sigma_k=\sigma_k-\sigma_{k+1}$, which increases under the shifted noise schedule as the jump from $s$ to $t$ gets longer (Figure~\ref{fig:stage1_curriculum_dsigma}b; for schedule details, see Appendix~\ref{app:time_coordinates}):
\begin{equation*}
    \mathcal{L}=\mathbb{E}\Bigl[\bigl\|\Delta\sigma_k\,\bigl(\pi(\hat{x}_t,t)-v_\phi(\hat{x}_t,t)\bigr)\bigr\|_2^2\Bigr].
\end{equation*}
From a DAgger perspective, this is equivalent to matching the teacher's one-step displacement (action) $\Delta\sigma_k\,v_\phi$ rather than the raw velocity $v_\phi$. In the final segment, however, $\Delta\sigma_k$ becomes excessively large near $t=0$, so we omit the curriculum and $\Delta\sigma$ weighting there.

\paragraph{Guided initialization}
The student starts from the unguided base model, whereas the target teacher $v_\phi$ uses guidance. Because absorbing this guidance alone already requires substantial training (see Appendix~\ref{app:experimental_details}), learning guidance simultaneously with on-policy \piflow slows down convergence. To decouple guidance distillation from \piflow, before Stage~1 we distill the guided teacher into the student network via knowledge distillation (KD),
\begin{equation*}
    \mathcal{L}_{\mathrm{KD}}=\mathbb{E}_{x_0,x_1,t}\bigl\|\pi(x_t,t)-v_\phi(x_t,t)\bigr\|_2^2,
\end{equation*}
where $x_t=(1-t)x_0+tx_1$.

\subsection{Stage 2: Distilling Trajectories to 1--2 NFE}
\label{sec:stage2}

At 1--2 NFE, we find that even with a jump-length curriculum, the jumps are too long for the student to generate reliable query states $\hat{x}_t$ (Section~\ref{sec:ablation}). To learn a 1--2 NFE policy without querying $v_\phi$ at student-generated states, Stage~2 distills the frozen 4-NFE model from Stage~1 into a 1--2 NFE student along the 4-NFE model's own trajectories (Figure~\ref{fig:stage2_dagger}), and optimizes this objective over a fixed set of trajectories so that training converges reliably.

\begin{figure}[t]
\centering
\includegraphics[width=\linewidth]{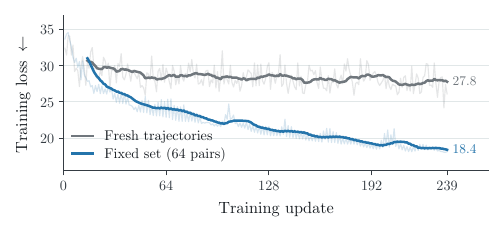}
\caption{\textbf{Stage~2 training loss on Wan2.1-1.3B.} With fresh prompt--noise pairs at every update, the loss plateaus early. On a fixed set of 64 pairs with full-batch updates, the training loss decreases steadily. Both runs use the same objective and optimizer.} 
\label{fig:stage2_loss}
\end{figure}

\paragraph{Progressive \piflow}
Inspired by PSD (Eq.~\eqref{eq:psd}), we train a 2-NFE student policy $\pi^S$ to imitate a frozen 4-NFE teacher policy $\pi^T$ by distilling two short steps into one long step (Figure~\ref{fig:stage2_dagger}). In standard DAgger, the student rolls out $\pi^S$ to intermediate states $\hat{x}_t$ and matches the teacher's action at each visited state. However, because our velocity policies depend only on time and not on the intermediate state $\hat{x}_t$ (Section~\ref{sec:preliminaries}), matching actions along the trajectory does not require student rollouts and reduces directly to matching displacements over action intervals $\Delta\sigma$:
\begin{equation}
    \mathcal{L}=\mathbb{E}\Bigl[\sum\bigl\|\Delta\sigma\,\bigl(\pi^S-\pi^T\bigr)\bigr\|_2^2\Bigr],
    \label{eq:stage2_loss}
\end{equation}
where $\pi^T$ is obtained by rolling out the frozen 4-NFE model from random noise, and $\pi^S$ is predicted by the 2-NFE student at the initial noise and the midpoint of this 4-NFE trajectory. For the DV policy, the sum matches per-interval actions across the remaining grid steps with unit weights in the second step, whereas for SMD it matches the accumulated displacement at student step boundaries (Appendices~\ref{app:experimental_details} and~\ref{app:t2i}). For 1 NFE, the same objective distills the full 4-NFE trajectory into a single student step from initial noise.

\paragraph{Fixed trajectory set}
Empirically, sampling fresh teacher trajectories to distill at every update causes the Stage~2 loss to plateau early (Figure~\ref{fig:stage2_loss}), yielding limited 2-NFE quality (Table~\ref{tab:abl_fixed_set}). Instead, we construct a fixed set of 4-NFE teacher trajectories, precompute them once before training, and minimize Eq.~\eqref{eq:stage2_loss} over this fixed set using full-batch updates at every step. Training on the fixed set allows the loss to decrease steadily (Figure~\ref{fig:stage2_loss}) and substantially improves 2-NFE quality on unseen evaluation prompts (Table~\ref{tab:abl_fixed_set}), with a moderate trade-off in sample diversity (Section~\ref{sec:main_results}; for held-out loss analysis, see Appendix~\ref{app:stage2_heldout}). 

\section{Experiments}
\label{sec:experiments}

\begin{figure*}[!t]
\centering
\includegraphics[width=\linewidth]{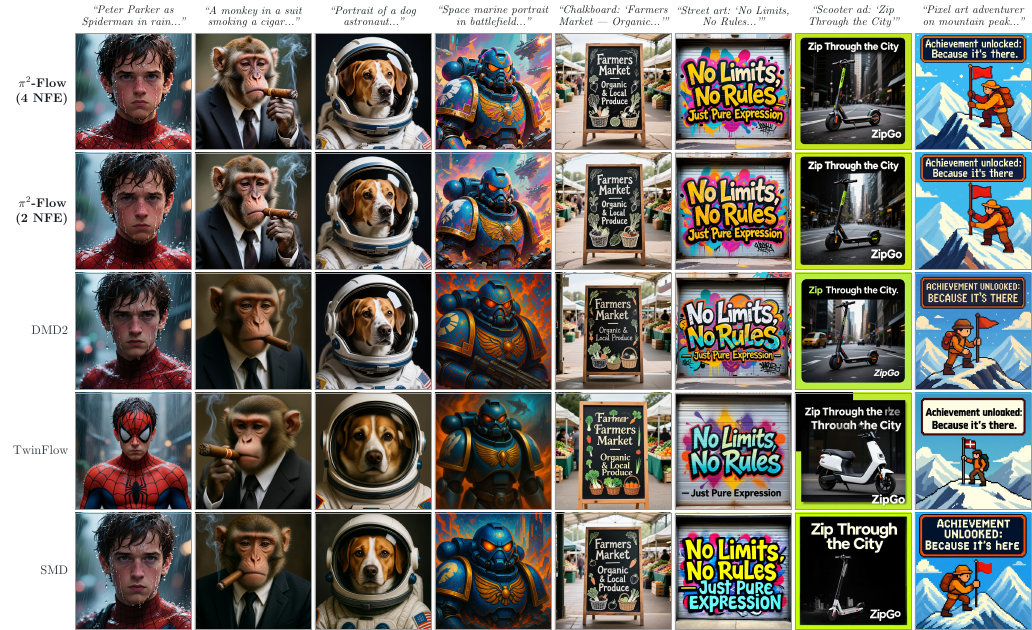}
\caption{\textbf{Qualitative comparison on Qwen-Image.} \method at 4 and 2 NFE compared with 4-NFE baselines ($1024\times1024$).}
\label{fig:qualitative_t2i}
\end{figure*}

\subsection{Setup}
\label{sec:setup}

\paragraph{Models}
We evaluate \method on text-to-image generation with Qwen-Image \citep{wu2025qwen} at $1024\times1024$ using the SMD policy \citep{zhang2026simplifying}, and on text-to-video generation with Wan2.1-T2V 1.3B and 14B \citep{wan2025wan} (81 frames at $832\times480$) using the DV policy \citep{shaul2026parallel}. For full training details, hyperparameters, and compute budgets, see Appendix~\ref{app:experimental_details}.

\paragraph{Baselines}
On Qwen-Image, we compare against the distribution-matching DMD2 \citep{yin2024improved} and TwinFlow \citep{cheng2026twinflow}, and the \piflow-based \piflow \citep{chen2026pi}, SMD \citep{zhang2026simplifying}, and PDD \citep{shaul2026parallel}. On Wan2.1, we compare against the 50-step guided teacher sampled with UniPC \citep{zhao2023unipc}, the DMD-based rCM \citep{zheng2026large} and AnyFlow \citep{gu2026anyflow}, and the \piflow-based PDD \citep{shaul2026parallel} and SMD \citep{zhang2026simplifying}. Rows marked $^*$ evaluate official checkpoints, while $^\dagger$ denotes our reproduction following the official recipe (for published PDD numbers, see Appendix~\ref{app:pdd_published}).

\paragraph{Evaluation}
For text-to-image generation, we report OneIG-Bench \citep{chang2026oneig} (overall and diversity), DPG-Bench \citep{hu2024ella}, GenEval \citep{ghosh2023geneval}, HPSv2.1 \citep{wu2023human}, and PickScore \citep{kirstain2023pick}. For text-to-video generation, we report five-seed means of VBench \citep{huang2024vbench} Total, Quality, Semantic, and dynamic degree on the extended prompts of \citet{huang2026self}. Following PDD \citep{shaul2026parallel}, we measure sample diversity on the same five seeds as the mean pairwise feature distance among the five videos per prompt. We report cosine ($1-\cos$) and L2 distances in V-JEPA~2 \citep{assran2025v} and VideoMAE~V2 \citep{wang2023videomae} feature spaces. For protocol details, see Appendix~\ref{app:experimental_details}.

\subsection{Main Results}
\label{sec:main_results}

\begin{figure}[!t]
\centering
\includegraphics[width=\linewidth]{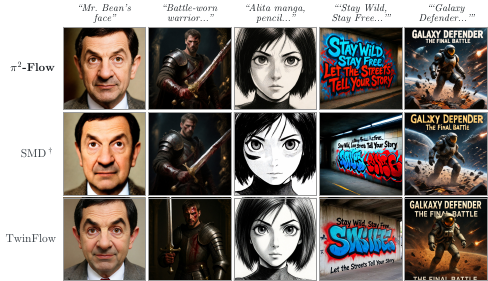}
\caption{\textbf{Qualitative comparison on Qwen-Image at 1 NFE.} \method compared with 1-NFE baselines ($1024\times1024$).}
\label{fig:qualitative_1nfe}
\end{figure}

\paragraph{Text-to-image generation}
Table~\ref{tab:t2i} and Figures~\ref{fig:qualitative_t2i}--\ref{fig:qualitative_1nfe} compare \method against prior distillation methods on Qwen-Image at 4, 2, and 1 NFE. Built on the SMD policy, \method outperforms both distribution-matching baselines (DMD2 and TwinFlow) and prior \piflow-based baselines (\piflow, SMD, and PDD$^\dagger$) on most benchmarks across all step budgets. For additional results and samples, see Appendix~\ref{app:t2i} and Figure~\ref{fig:gallery_t2i_1nfe}. 

\begin{table}[!t]
\centering
\caption{\textbf{Text-to-image generation on Qwen-Image.} We report OneIG-Bench~\citep{chang2026oneig}, DPG-Bench~\citep{hu2024ella}, GenEval~\citep{ghosh2023geneval}, HPSv2.1 (HPS)~\citep{wu2023human}, PickScore (Pick)~\citep{kirstain2023pick}, and OneIG-Bench diversity. $^*$Our evaluation of the official checkpoint. $^\dagger$Our reproduction with the official recipe. Within each block, {\setlength{\fboxsep}{1pt}\colorbox{vbbestbg}{\textbf{bold}}: best; \colorbox{vbsecondbg}{\underline{underlined}}: second best; \colorbox{vbthirdbg}{shaded}: third best}. See Appendix~\ref{app:t2i} for details.}
\label{tab:t2i}
\small
\setlength{\tabcolsep}{2.2pt}
\renewcommand{\arraystretch}{0.92}
\begin{tabular}{lcccccc}
\toprule
Method & OneIG & DPG & GenEval & HPS & Pick & Diversity \\
\midrule
\multicolumn{7}{l}{\textit{4 NFE}} \\
DMD2$^*$~\citep{yin2024improved} & .503 & 88.07 & \vbsecond{.864} & \vbsecond{32.05} & \vbsecond{22.91} & .120 \\ 
$\pi$-Flow$^*$~\citep{chen2026pi} & \vbthird{.513} & 88.04 & \vbthird{.863} & 30.72 & 22.63 & \vbbest{.185} \\ 
TwinFlow$^*$~\citep{cheng2026twinflow} & .487 & 86.39 & .814 & 30.22 & 22.24 & \vbthird{.151} \\
SMD$^*$~\citep{zhang2026simplifying} & \vbsecond{.520} & \vbsecond{88.52} & \vbbest{.869} & \vbthird{31.42} & \vbthird{22.81} & .136 \\
PDD$^\dagger$~\citep{shaul2026parallel} & .495 & \vbthird{88.10} & .862 & 31.32 & 22.73 & \vbsecond{.168} \\ 
\method (ours) & \vbbest{.527} & \vbbest{88.69} & .862 & \vbbest{32.46} & \vbbest{22.94} & .135 \\ 
\midrule
\multicolumn{7}{l}{\textit{2 NFE}} \\
TwinFlow$^*$~\citep{cheng2026twinflow} & \vbthird{.476} & 86.93 & .822 & \vbthird{30.30} & 22.34 & \vbthird{.132} \\
PDD$^\dagger$~\citep{shaul2026parallel} & .471 & \vbthird{87.58} & \vbsecond{.861} & 29.74 & \vbthird{22.44} & \vbbest{.168} \\
SMD$^\dagger$~\citep{zhang2026simplifying} & \vbsecond{.492} & \vbsecond{87.68} & \vbthird{.854} & \vbsecond{30.63} & \vbsecond{22.66} & .126 \\ 
\method (ours) & \vbbest{.504} & \vbbest{88.64} & \vbbest{.867} & \vbbest{31.74} & \vbbest{22.90} & \vbsecond{.141} \\ 
\midrule
\multicolumn{7}{l}{\textit{1 NFE}} \\
TwinFlow$^*$~\citep{cheng2026twinflow} & \vbbest{.465} & \vbthird{86.76} & \vbthird{.830} & \vbthird{29.45} & \vbthird{22.24} & \vbthird{.122} \\ 
SMD$^\dagger$~\citep{zhang2026simplifying} & \vbsecond{.423} & \vbsecond{87.46} & \vbsecond{.832} & \vbsecond{29.61} & \vbsecond{22.32} & \vbsecond{.139} \\ 
\method (ours) & \vbthird{.407} & \vbbest{87.57} & \vbbest{.868} & \vbbest{29.83} & \vbbest{22.44} & \vbbest{.146} \\ 
\bottomrule
\end{tabular}
\end{table}%

\begin{table*}[!t]
\centering
\caption{\textbf{Text-to-video generation on Wan2.1 at 4 and 2 NFE.} VBench scores and dynamic degree are five-seed means; the V-JEPA~2 and VideoMAE~V2 columns measure diversity as the mean pairwise feature distance among five videos per prompt (higher is more diverse). Annotations and highlighting follow Table~\ref{tab:t2i}; the teacher is not ranked.}
\label{tab:main}
\small
\setlength{\tabcolsep}{4.0pt}
\begin{tabular}{lllccccccccc}
\toprule
& & & & \multicolumn{4}{c}{VBench $\uparrow$} & \multicolumn{2}{c}{V-JEPA 2} & \multicolumn{2}{c}{VideoMAE V2} \\
\cmidrule(lr){5-8}\cmidrule(lr){9-10}\cmidrule(lr){11-12}
Model & Method & Type & NFE & Total & Quality & Semantic & Dynamic & Cos & L2 & Cos & L2 \\
\midrule
\multirow{10}{*}{Wan2.1-1.3B} & UniPC (Teacher)~\citep{zhao2023unipc} & ODE & $50\times2$ & 81.87 & 82.63 & 78.84 & 66.2 & 0.0997 & 28.9 & 0.0217 & 3.41 \\
\cmidrule{2-12}
& rCM$^*$~\citep{zheng2026large} & DMD & 4 & 84.13 & 85.00 & \vbsecond{80.65} & \vbthird{81.4} & 0.0634 & 22.7 & 0.0126 & 2.60 \\
& AnyFlow$^*$~\citep{gu2026anyflow} & DMD & 4 & \vbsecond{84.89} & \vbthird{85.47} & \vbbest{82.57} & 69.0 & 0.0537 & 21.2 & 0.0102 & 2.35 \\
& PDD$^\dagger$~\citep{shaul2026parallel} & FlowMap & 4 & 84.08 & 85.22 & 79.49 & \vbbest{87.8} & \vbbest{0.1068} & \vbbest{29.5} & \vbbest{0.0252} & \vbbest{3.72} \\
& SMD$^*$~\citep{zhang2026simplifying} & FlowMap & 4 & \vbthird{84.52} & \vbsecond{85.63} & \vbthird{80.06} & 75.4 & \vbsecond{0.0801} & \vbsecond{26.1} & \vbsecond{0.0163} & \vbsecond{2.95} \\
& \method (ours) & FlowMap & 4 & \vbbest{85.22} & \vbbest{86.74} & 79.17 & \vbsecond{85.8} & \vbthird{0.0772} & \vbthird{25.3} & \vbthird{0.0134} & \vbthird{2.72} \\
\cmidrule{2-12}
& rCM$^*$~\citep{zheng2026large} & DMD & 2 & \vbsecond{84.10} & \vbsecond{84.85} & \vbsecond{81.13} & \vbthird{77.2} & \vbthird{0.0626} & \vbthird{22.7} & \vbsecond{0.0125} & \vbsecond{2.58} \\
& AnyFlow$^*$~\citep{gu2026anyflow} & DMD & 2 & \vbthird{83.98} & 84.40 & \vbbest{82.30} & 61.0 & 0.0522 & 21.1 & 0.0096 & 2.29 \\
& PDD$^\dagger$~\citep{shaul2026parallel} & FlowMap & 2 & 83.54 & \vbthird{84.80} & 78.52 & \vbbest{85.0} & \vbbest{0.1068} & \vbbest{29.6} & \vbbest{0.0258} & \vbbest{3.76} \\
& \method (ours) & FlowMap & 2 & \vbbest{84.56} & \vbbest{86.02} & \vbthird{78.72} & \vbsecond{84.0} & \vbsecond{0.0639} & \vbsecond{23.0} & \vbthird{0.0104} & \vbthird{2.41} \\
\midrule
\multirow{10}{*}{Wan2.1-14B} & UniPC (Teacher)~\citep{zhao2023unipc} & ODE & $50\times2$ & 82.79 & 83.26 & 80.88 & 57.4 & 0.1023 & 29.4 & 0.0242 & 3.58 \\
\cmidrule{2-12}
& rCM$^*$~\citep{zheng2026large} & DMD & 4 & \vbsecond{84.87} & 85.34 & \vbsecond{83.02} & 62.8 & 0.0544 & 21.0 & 0.0122 & 2.48 \\
& AnyFlow$^*$~\citep{gu2026anyflow} & DMD & 4 & \vbbest{85.30} & \vbsecond{85.89} & \vbthird{82.97} & \vbthird{71.6} & \vbthird{0.0609} & \vbthird{22.4} & 0.0134 & 2.63 \\
& PDD$^\dagger$~\citep{shaul2026parallel} & FlowMap & 4 & 84.32 & 84.64 & \vbbest{83.04} & 58.4 & \vbbest{0.0957} & \vbbest{28.2} & \vbbest{0.0230} & \vbbest{3.48} \\
& SMD$^*$~\citep{zhang2026simplifying} & FlowMap & 4 & 84.64 & \vbthird{85.40} & 81.57 & \vbsecond{77.4} & 0.0593 & 21.8 & \vbsecond{0.0155} & \vbsecond{2.90} \\
& \method (ours) & FlowMap & 4 & \vbthird{84.84} & \vbbest{86.25} & 79.19 & \vbbest{84.4} & \vbsecond{0.0708} & \vbsecond{24.2} & \vbthird{0.0143} & \vbthird{2.78} \\
\cmidrule{2-12}
& rCM$^*$~\citep{zheng2026large} & DMD & 2 & \vbsecond{84.67} & \vbthird{85.13} & \vbsecond{82.85} & \vbthird{56.6} & 0.0540 & 21.0 & \vbsecond{0.0124} & \vbthird{2.51} \\
& AnyFlow$^*$~\citep{gu2026anyflow} & DMD & 2 & \vbbest{85.01} & \vbsecond{85.50} & \vbbest{83.03} & \vbsecond{64.2} & \vbthird{0.0590} & \vbthird{22.2} & \vbthird{0.0123} & \vbsecond{2.54} \\
& PDD$^\dagger$~\citep{shaul2026parallel} & FlowMap & 2 & 83.59 & 84.00 & \vbthird{81.95} & 53.2 & \vbbest{0.0926} & \vbbest{27.8} & \vbbest{0.0221} & \vbbest{3.40} \\
& \method (ours) & FlowMap & 2 & \vbthird{84.39} & \vbbest{85.54} & 79.76 & \vbbest{83.0} & \vbsecond{0.0613} & \vbsecond{22.5} & 0.0112 & 2.47 \\
\bottomrule
\end{tabular}
\end{table*}

\begin{figure*}[!t]
\centering
\includegraphics[width=\linewidth]{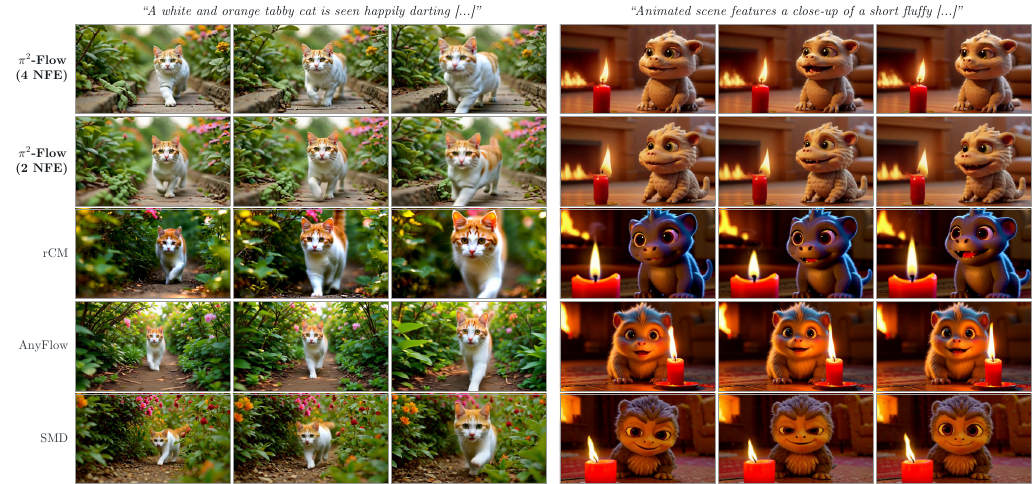}
\caption{\textbf{Qualitative comparison on Wan2.1-1.3B.} \method at 4 and 2 NFE compared with 4-NFE baselines ($t\in\{0.5,2.5,4.5\}$\,s).}
\label{fig:qualitative_t2v}
\end{figure*}

\paragraph{Text-to-video generation}
Table~\ref{tab:main} and Figure~\ref{fig:qualitative_t2v} evaluate \method on Wan2.1-1.3B and 14B at 4 and 2 NFE. On Wan2.1-1.3B, \method achieves the highest VBench Total and Quality scores at both 4 and 2 NFE, surpassing all DMD-based and \piflow-based baselines. On Wan2.1-14B, \method likewise achieves the highest VBench Quality score and dynamic degree at both 4 and 2 NFE, outperforming all \piflow-based baselines and matching or approaching the DMD-based baselines in Total score (for detailed comparisons, see Appendix~\ref{app:per_baseline}). 

\paragraph{Sample diversity}
\begin{figure*}[!t]
\centering
\includegraphics[width=\linewidth]{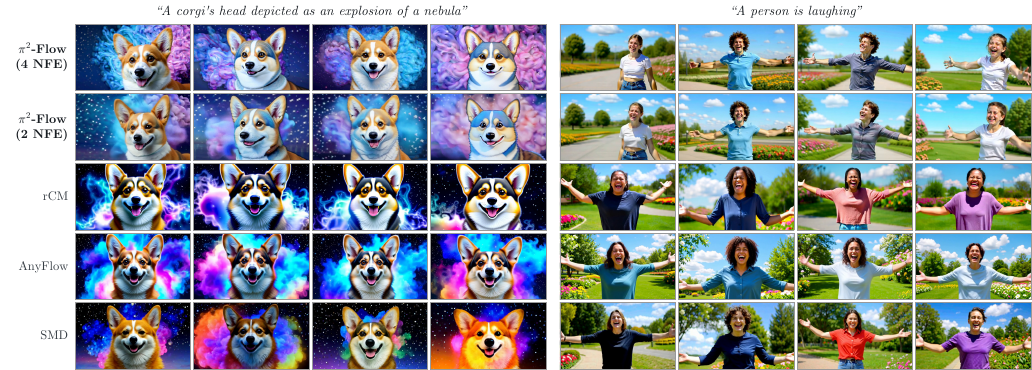}
\caption{\textbf{Sample diversity on Wan2.1-1.3B.} Each frame is taken at $t=2.5$\,s from a video generated with a different seed (\method at 4 and 2 NFE vs.\ 4-NFE baselines).}
\label{fig:qualitative_seeds}
\end{figure*}%
\begin{table*}[!t]
\begin{minipage}[t]{\columnwidth}
\centering
\caption{\textbf{Stage~2 objective.} Evaluated on Wan2.1-1.3B at 2 NFE. All variants are initialized from the Stage~1 model and trained on fresh prompt--noise pairs.}
\label{tab:abl_two_stages}
\small
\renewcommand{\arraystretch}{0.88}
\begin{tabular}{lc}
\toprule
Objective & VBench $\uparrow$ \\
\midrule
\rowcolor{gray!15} \method (ours, fresh pairs) & \textbf{83.51} \\ 
\piflow (curriculum + $\Delta\sigma$) & 82.89 \\ 
\piflow (uniform $t$) & 83.17 \\ 
\bottomrule
\end{tabular}
\end{minipage}\hfill
\begin{minipage}[t]{\columnwidth}
\centering
\caption{\textbf{Trajectory set in Stage~2.} Evaluated on Wan2.1-1.3B at 2 NFE. Both rows train progressive \piflow from the Stage~1 model using either fresh prompt--noise pairs or a fixed set of 64 pairs. Diversity is measured by V-JEPA~2 and VideoMAE~V2 cosine distances.}
\label{tab:abl_fixed_set}
\small
\setlength{\tabcolsep}{2.2pt}
\renewcommand{\arraystretch}{0.88}
\begin{tabular}{lccc}
\toprule
Trajectory set & VBench $\uparrow$ & V-JEPA 2 $\uparrow$ & VideoMAE V2 $\uparrow$ \\
\midrule
\rowcolor{gray!15} Fixed set (ours) & \textbf{84.56} & 0.0639 & 0.0104 \\ 
Fresh pairs & 83.51 & \textbf{0.0724} & \textbf{0.0125} \\ 
\bottomrule
\end{tabular}
\end{minipage}
\end{table*}%
Because \method distills the teacher's trajectories directly rather than optimizing a mode-seeking DMD loss, it preserves stronger sample diversity than DMD baselines (Tables~\ref{tab:t2i} and~\ref{tab:main}, Figure~\ref{fig:qualitative_seeds}). On Qwen-Image, \method preserves sample diversity across 4, 2, and 1 NFE without collapsing at low step counts, exceeding DMD2 at 4 NFE and achieving the highest diversity at 1 NFE. On Wan2.1, \method preserves stronger sample diversity than the DMD-based baselines across both model sizes while outperforming prior \piflow-based baselines in visual quality, with Stage~2 trading a moderate amount of diversity for 2-NFE quality (Tables~\ref{tab:main} and~\ref{tab:abl_fixed_set}). 

\subsection{Ablation Studies}
\label{sec:ablation}

We conduct ablation studies on Wan2.1-1.3B and report five-seed mean VBench Total scores. For additional ablations on query schedules, off-policy sources, and fixed-set composition, see Appendix~\ref{app:ablation_extra}.

\paragraph{Stage 1}
To assess the contribution of each component in Stage~1, we ablate guided initialization (KD) and the jump-length curriculum with $\Delta\sigma$ action weighting at 4 NFE (Table~\ref{tab:abl_stage1}). Removing either KD or the curriculum with $\Delta\sigma$ weighting lowers VBench, and removing both---reducing to standard \piflow from the base model with uniform $t$ sampling---causes a substantial drop. Furthermore, applying either the curriculum alone or $\Delta\sigma$ weighting alone performs worse than uniform $t$ sampling (Table~\ref{tab:abl_schedule} in Appendix~\ref{app:ablation_extra}), confirming that the curriculum and $\Delta\sigma$ action weighting must be used together so that less-visited long jumps receive sufficient weight. 

\begin{table}[!t]
\centering
\caption{\textbf{Contribution of each Stage~1 component.} Evaluated on Wan2.1-1.3B at 4 NFE. Removing both components gives \piflow from the base model with uniform $t$ sampling.}
\label{tab:abl_stage1}
\small
\renewcommand{\arraystretch}{0.86}
\begin{tabular}{lc}
\toprule
Variant & VBench $\uparrow$ \\
\midrule
\rowcolor{gray!15} Ours (Stage~1) & \textbf{85.22} \\
\quad $-$ KD & 84.23 \\
\quad $-$ curriculum and $\Delta\sigma$ & 84.51 \\
\quad $-$ both & 83.00 \\
\bottomrule
\end{tabular}
\vspace{-4pt}
\end{table}

\paragraph{Stage 2}
We examine two questions for 2-NFE distillation: whether progressive \piflow is necessary over standard \piflow, and whether the fixed trajectory set is necessary. First, Table~\ref{tab:abl_two_stages} compares progressive \piflow against training a 2-NFE student directly with on-policy \piflow from the same Stage~1 initialization on fresh prompt--noise pairs (for KD initialization, see Table~\ref{tab:abl_direct2} in Appendix~\ref{app:ablation_extra}). Direct 2-NFE \piflow with either our curriculum or uniform $t$ sampling falls behind progressive \piflow, confirming that avoiding long-jump teacher queries improves 2-NFE distillation. Second, Table~\ref{tab:abl_fixed_set} compares optimizing progressive \piflow on fresh prompt--noise pairs against a fixed set of 64 trajectories with full-batch updates. While fresh pairs preserve higher diversity, their training loss plateaus early (Figure~\ref{fig:stage2_loss}). Training on the fixed set substantially improves VBench while retaining higher V-JEPA~2 diversity than the 2-NFE DMD baselines in Table~\ref{tab:main}. 

\section{Conclusion and Limitations}
\label{sec:conclusion}

We have shown that \piflow struggles to learn long jumps because of state-dependent teacher reliability, as velocity errors integrated over a long jump carry student queries out of the teacher's reliable region. Building on this analysis, \method pairs a jump-length curriculum with $\Delta\sigma$ action weighting and guided initialization in Stage~1 to keep on-policy queries reliable at 4 NFE, and distills the resulting 4-NFE model into a 1--2 NFE student via progressive \piflow on a fixed trajectory set in Stage~2. Across text-to-image (Qwen-Image at 4, 2, and 1 NFE) and text-to-video (Wan2.1-1.3B and 14B at 4 and 2 NFE) generation, \method outperforms prior \piflow-based methods and achieves visual quality superior or comparable to DMD-based methods, while preserving higher overall sample diversity than DMD. 

\paragraph{Limitations}
While \method achieves the highest VBench Quality scores on Wan2.1, its Semantic scores lag behind those of the DMD-based baselines, particularly on Wan2.1-14B (Table~\ref{tab:main}). In addition, on Wan2.1, distilling a fixed set of trajectories in Stage~2 reduces sample diversity at 2 NFE compared to our 4-NFE model (Tables~\ref{tab:main} and~\ref{tab:abl_fixed_set}). Improving semantic alignment alongside visual quality and preserving 4-NFE diversity at 2 NFE remain open directions for future work. 

\par
{
    \small
    \bibliographystyle{ieeenat_fullname}
    \bibliography{references}
}

\clearpage
\maketitlesupplementary
\appendix

\section{Implementation Details}
\label{app:experimental_details}

\subsection{Guided Teacher}
\label{app:guidance}

The teacher velocity combines classifier-free guidance \citep{ho2022classifier} with skip-layer guidance \citep{hyung2025spatiotemporal}. Let $v(x,t,c)$ be the pretrained velocity for prompt $c$, and let $\tilde{v}(x,t,c_{\mathrm{neg}})$ be the velocity for the negative prompt $c_{\mathrm{neg}}$ with transformer block $\ell$ partially skipped, replacing its output $B_\ell(h)$ by $(1-u)B_\ell(h)+u\,h$. The guided teacher is
\begin{equation*}
    v_\phi(x,t)=\tilde{v}(x,t,c_{\mathrm{neg}})+w\bigl[v(x,t,c)-\tilde{v}(x,t,c_{\mathrm{neg}})\bigr].
\end{equation*}
We use $w=9$ and $u=1.0$, a hard skip, with $\ell=10$ for Wan2.1-1.3B and $\ell=12$ for Wan2.1-14B. Each teacher evaluation therefore costs two network evaluations; the student uses no guidance at inference.

\subsection{Time Grid and Policy}
\label{app:time_coordinates}
\label{app:dv_policy}

The shifted schedule maps uniform scheduler timesteps $r_k=1-k/K$ to noise levels
\begin{equation*}
    \sigma_k=\frac{\lambda r_k}{1+(\lambda-1)r_k},\qquad r_k=1-k/K,
\end{equation*}
with $\lambda=6$, so the grid is uniform in the scheduler coordinate $r$, and the step size $\Delta\sigma_k=\sigma_k-\sigma_{k+1}$ grows toward the clean end. The 4-NFE sources are at $\sigma_0$, $\sigma_{K/4}$, $\sigma_{K/2}$, and $\sigma_{3K/4}=2/3$, and the 2-NFE sources are at $\sigma_0$ and $\sigma_{K/2}$ ($r=1$ and $0.5$).

As in \piflow \citep{chen2026pi}, the DV policy depends only on $\tau$ and the grid velocities $[v_0,\dots,v_K]$ predicted at the source, so the rollout $\Phi^\theta_{t\leftarrow s}(x_s)$ is a closed-form weighted sum of these velocities. The velocities are produced by $K+1$ parallel copies of the final output projection of the base network, each initialized from the pretrained projection so that every grid point initially predicts the base velocity.

\subsection{Training}

\paragraph{Common settings}
All networks run in BF16, while policy integration and the losses are computed in FP32. All optimizers are AdamW without weight decay, with a constant learning rate and a global batch size of 64 (256 in Stages~1 and~2 on Wan2.1-14B).

\begin{figure}[!ht]
\centering
\includegraphics[width=0.78\linewidth]{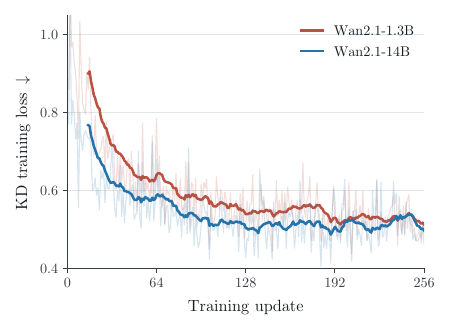}
\caption{\textbf{KD training loss during guided initialization.} Distilling the strongly guided teacher ($w=9$, $u=1.0$) into the unguided base model takes roughly 256 updates to converge on both Wan2.1-1.3B and Wan2.1-14B.}
\label{fig:kd_loss}
\end{figure}

\paragraph{KD}
The student network, initialized from the base model, regresses the guided teacher velocity on 16,384 videos generated by the guided teacher, noised as $x_t=(1-t)x_0+tx_1$ with stratified uniform sampling of the scheduler coordinate. We train for 256 updates with learning rate $10^{-5}$, $\beta=(0.9,0.95)$, and gradient clipping at 1, over which the KD training loss converges on both model sizes (Figure~\ref{fig:kd_loss}).

\paragraph{Stage 1}
The student starts from the KD checkpoint. Each update rolls out all four segments on-policy from noise, carrying the student's own state from source to source, with one query per segment. Prompts are the extended VidProM prompts \citep{wang2024vidprom,huang2026self}. We train for 256 updates with learning rate $10^{-5}$, $\beta=(0,0.999)$, and gradient clipping at 100. On Wan2.1-14B, we use a batch size of 256 instead of 64 to preserve sample diversity (Section~\ref{app:pdd_published}).

To keep the variance of the jump-length curriculum low within each batch, we split the $K/4=32$ grid steps of each of the first three segments into $B$ equal-width bins, where $B$ is the global batch size. At update $i$ of 256, the $\lceil B\,i/256\rceil$ bins closest to the source are active, and each sample is assigned to an active bin and draws $t$ uniformly within it. In each of these segments, the squared step sizes $\Delta\sigma_k^2$ are normalized to unit mean so that $\Delta\sigma$ weighting keeps the loss scale. In the final segment, $t$ is sampled uniformly over the whole segment from the first update, with unit weights.

\paragraph{Stage 2}
Both the 2-NFE student and the frozen 4-NFE model are initialized from the final Stage~1 checkpoint. Each of the 64 prompt--noise pairs (256 on Wan2.1-14B) is rolled out once with the 4-NFE model in four steps to record the midpoint state and the target velocities $\pi^T(\sigma_k)$ across all $K=128$ grid steps (Eq.~\eqref{eq:stage2_loss}). On the first half of the grid ($k<K/2$), the weights $\Delta\sigma_k^2$ are normalized to unit mean over $k\in\{0,\dots,K/2-1\}$, while the second half ($k\ge K/2$) uses unit weights. The loss in Eq.~\eqref{eq:stage2_loss} is averaged over latent coordinates and samples. We train for 512 full-batch updates with learning rate $2\times10^{-6}$, $\beta=(0,0.999)$, and gradient clipping at 100.

\paragraph{Training budget}
Table~\ref{tab:budget} lists the training cost of each stage. All runs use NVIDIA B200 GPUs: Wan2.1-1.3B trains on one node with 8 GPUs and Wan2.1-14B on four nodes with 32 GPUs. GPU-hours are the summed time of the training updates times the number of GPUs; they exclude model loading, checkpointing, and the one-time rollouts of the 4-NFE model on the Stage~2 set. The three stages take 7.8 hours in total on 1.3B and 29.8 hours on 14B.

\begin{table}[!ht]
\centering
\caption{\textbf{Training budget.} All stages use a global batch size of 64, except Stages~1 and~2 on Wan2.1-14B (256).}
\label{tab:budget}
\small
\renewcommand{\arraystretch}{0.88}
\begin{tabular}{lcccc}
\toprule
& \multicolumn{2}{c}{Wan2.1-1.3B} & \multicolumn{2}{c}{Wan2.1-14B} \\
\cmidrule(lr){2-3}\cmidrule(lr){4-5}
Stage & Updates & GPU-h & Updates & GPU-h \\
\midrule
KD & 256 & 15.5 & 256 & 64.7 \\ 
Stage 1 & 256 & 12.1 & 256 & 237.2 \\ 
Stage 2 & 512 & 34.6 & 512 & 652.2 \\ 
\midrule
Total & 1024 & 62.2 & 1024 & 954.1 \\
\bottomrule
\end{tabular}
\end{table}

\subsection{Evaluation}

We generate one video for each of the 946 extended prompts of Self-Forcing \citep{huang2026self} with seeds 0--4 and average the VBench scores over the five seeds. Following PDD \citep{shaul2026parallel}, sample diversity is computed on the same videos with V-JEPA~2 ViT-g \citep{assran2025v} and VideoMAE~V2 giant \citep{wang2023videomae}. The $\ell_2$ distance uses unnormalized embeddings, so its scale differs between the two encoders. Videos from all models are saved in the same format before encoding.

\subsection{Teacher Continuation}
\label{app:teacher_reliability}

Figure~\ref{fig:sec41_continuation} uses 64 prompts on Wan2.1-1.3B, each paired with its own noise. For each prompt, the guided teacher first generates a reference trajectory with 128 Euler steps on the time grid. From pure noise, the student jumps to level $t$, and the guided teacher finishes generation from the reached state with DPM-Solver++(2M). We compare this video with the one finished from the reference state at the same $t$, using the CLIP score and VBench imaging quality. The initialized student is the KD model, and the curriculum student is the Stage~1 model after 64, 128, 192, and 256 updates, when the curriculum first reaches jumps of 8, 16, 24, and 32 steps. 

\section{Published PDD Results}
\label{app:pdd_published}

Table~\ref{tab:pdd_published} lists the VBench scores reported in the PDD paper \citep{shaul2026parallel} next to our reproduction. Following the official recipe, our reproduction evaluates a checkpoint every 25 updates and reports the best one. The main comparison (Table~\ref{tab:main}) uses the reproduction because it shares prompts, seeds, and the evaluation pipeline with every other row. Our reproduction scores below the published numbers. On Wan2.1-14B, training Stage~1 with a batch size of 64 instead of 256 raises the Total score above the published PDD, but lowers diversity (V-JEPA~2 cosine distance 0.0555 vs.\ 0.0708), so we use 256. 

\begin{table}[!ht]
\centering
\caption{\textbf{Published and reproduced PDD at 4 NFE (VBench).} $^\ddagger$Reported in the PDD paper. $^\dagger$Our reproduction, as in Table~\ref{tab:main}.}
\label{tab:pdd_published}
\small
\renewcommand{\arraystretch}{0.88}
\setlength{\tabcolsep}{5pt}
\begin{tabular}{llccc}
\toprule
Wan2.1 & Method & Total & Quality & Semantic \\
\midrule
\rowcolor{gray!15} 1.3B & \method (ours) & \textbf{85.22} & \textbf{86.74} & 79.17 \\
& PDD$^\ddagger$ & 84.94 & 86.45 & 78.91 \\ 
& PDD$^\dagger$ & 84.08 & 85.22 & \textbf{79.49} \\
\midrule
\rowcolor{gray!15} 14B & \method (ours) & 84.84 & \textbf{86.25} & 79.19 \\
& \method, Stage~1 batch 64 & \textbf{85.13} & 86.19 & 80.90 \\
& PDD$^\ddagger$ & 84.92 & 85.71 & 81.77 \\ 
& PDD$^\dagger$ & 84.32 & 84.64 & \textbf{83.04} \\
\bottomrule
\end{tabular}
\vspace{-3pt}
\end{table}

\section{Text-to-Image on Qwen-Image}
\label{app:t2i}

\paragraph{Setup}
We build on the public SMD implementation for Qwen-Image~\citep{wu2025qwen} and keep its policy, loss, time grid, and optimizer. On top of it, we add the three parts of \method. KD regresses the teacher velocity under SMD's guidance on 8,192 teacher-generated images for 512 updates with a batch size of 64. Stage~1 then trains SMD for 1,000 updates on its categorized 120K prompts at $1024\times1024$, with our jump-length curriculum and $\Delta\sigma$ weighting over the first 512 updates; as on Wan, the final segment samples $t$ uniformly. In Stage~2, the 4-NFE model generates trajectories once for a fixed set of 64 prompt--noise pairs, 16 from each prompt category. Because SMD takes a single velocity per step, the 2-NFE student matches these trajectories at the step boundaries: its first step lands on the 4-NFE state at the midpoint, and its second step goes from that state to the final sample. We train for 512 full-batch updates with learning rate $2\times10^{-5}$ and $\beta=(0,0.999)$. For 1 NFE, Stage~2 distills the same 4-NFE trajectories into a single step that maps the initial noise directly to the final sample, using the same optimizer and 512-update schedule. Because SMD releases only a 4-NFE checkpoint, we train SMD$^\dagger$ directly at 2 and 1 NFE with the official code and recipe for 2,000 updates. 

\paragraph{Evaluation}
We report OneIG-Bench (English, overall and DreamSim diversity)~\citep{chang2026oneig}, DPG-Bench~\citep{hu2024ella}, GenEval~\citep{ghosh2023geneval}, HPSv2.1~\citep{wu2023human}, and PickScore~\citep{kirstain2023pick} at $1024\times1024$ with four images per prompt, using the same pipeline for every model. The official checkpoints are Qwen-Image-Lightning (4-step, V2.0) for DMD2, GM-Qwen (4-step) for \piflow, TwinFlow~\citep{cheng2026twinflow} with its released samplers, and the released SMD model. PDD$^\dagger$ is trained with the official recipe and evaluated every 250 updates; we report the best checkpoint, which is used at both 4 and 2 NFE.

\paragraph{Additional results}
Table~\ref{tab:t2i_smd} compares \method with SMD at 4 NFE. SMD$^\dagger$ is our reproduction with the official code and recipe, on which \method builds. \method improves on SMD$^\dagger$ in OneIG, DPG-Bench, HPSv2.1, and PickScore while matching it in GenEval, and outperforms the released SMD checkpoint in every quality metric except GenEval. Table~\ref{tab:t2i_extra} complements Table~\ref{tab:t2i}: sampling the 4-NFE Stage~1 model directly at 2 NFE without Stage~2 lowers every quality metric, and Stage~2 recovers the gap. For more qualitative comparisons, see Figures~\ref{fig:gallery_t2i_1}--\ref{fig:gallery_t2i_3}, and Figure~\ref{fig:gallery_t2i_1nfe} for 1 NFE.

\begin{table}[!ht]
\centering
\caption{\textbf{\method on top of SMD on Qwen-Image at 4 NFE.} $^*$Our evaluation of the official checkpoint. $^\dagger$Our reproduction with the official code and recipe, on which \method builds. HPS: HPSv2.1. Pick: PickScore.}
\label{tab:t2i_smd}
\small
\renewcommand{\arraystretch}{0.88}
\setlength{\tabcolsep}{1.8pt}
\begin{tabular}{lcccccc}
\toprule
Method & OneIG & DPG & GenEval & HPS & Pick & Diversity \\
\midrule
\rowcolor{gray!15} \method (ours) & \textbf{.527} & \textbf{88.69} & .862 & \textbf{32.46} & \textbf{22.94} & .135 \\ 
SMD$^*$ & .520 & 88.52 & \textbf{.869} & 31.42 & 22.81 & \textbf{.136} \\
SMD$^\dagger$ & .515 & 88.58 & .862 & 31.89 & 22.88 & .121 \\ 
\bottomrule
\end{tabular}
\vspace{-3pt}
\end{table}

\begin{table}[!ht]
\centering
\caption{\textbf{Stage~2 ablation on Qwen-Image at 2 NFE.} Stage~1 only: the 4-NFE model sampled at 2 NFE without Stage~2. HPS: HPSv2.1. Pick: PickScore.}
\label{tab:t2i_extra}
\small
\renewcommand{\arraystretch}{0.88}
\setlength{\tabcolsep}{1.8pt}
\begin{tabular}{lcccccc}
\toprule
Method & OneIG & DPG & GenEval & HPS & Pick & Diversity \\
\midrule
\rowcolor{gray!15} \method (ours) & \textbf{.504} & \textbf{88.64} & \textbf{.867} & \textbf{31.74} & \textbf{22.90} & .141 \\
\method, Stage~1 only & .482 & 87.17 & .847 & 29.36 & 22.16 & \textbf{.146} \\
\bottomrule
\end{tabular}
\vspace{-3pt}
\end{table}

\section{Additional Results}
\label{app:additional_results}

\vspace{-4pt}
\subsection{Comparison with Each Baseline}
\label{app:per_baseline}

On Wan2.1-1.3B, \method improves on PDD$^\dagger$ (84.08 at 4 NFE, 83.54 at 2 NFE) by 1.14 and 1.02, and on SMD at 4 NFE (84.52) by 0.70 (Table~\ref{tab:main}). On Wan2.1-14B at 4 NFE, \method reaches 84.84, above SMD (84.64) and PDD$^\dagger$ (84.32), close to rCM (84.87), and below AnyFlow (85.30), with the highest Quality score (86.25) and dynamic degree (84.4) in this block. At 2 NFE on Wan2.1-14B, it reaches 84.39, above PDD$^\dagger$ (83.59) and below AnyFlow (85.01) and rCM (84.67), with the highest Quality (85.54) and dynamic degree (83.0).

For diversity, PDD$^\dagger$ is at the level of the teacher (V-JEPA~2 cosine distance 0.1068 vs.\ 0.0997 on Wan2.1-1.3B at 4 NFE). At 2 NFE, \method is more diverse than AnyFlow on Wan2.1-1.3B under both encoders. On Wan2.1-14B at 2 NFE, it is more diverse than rCM and AnyFlow under V-JEPA~2 and slightly less diverse under VideoMAE~V2. Stage~2 lowers the V-JEPA~2 cosine distance of \method from 0.0772 to 0.0639 on 1.3B and from 0.0708 to 0.0613 on 14B.

\vspace{-4pt}
\subsection{Held-out Loss of Stage~2}
\label{app:stage2_heldout}

On 64 held-out prompt--noise pairs, the loss of the fixed-set run is lowest after 128 updates (29.05) and rises to 38.10 by update 512, whereas the fresh-pair run reaches 25.42 after 256 updates. Thus, rather than matching the average velocity field across all possible 4-NFE trajectories---where fresh-pair optimization plateaus early (Figure~\ref{fig:stage2_loss})---full-batch optimization on the fixed set closely fits a compact set of expert trajectories, which transfers to substantially higher 2-NFE visual quality on unseen evaluation prompts at a moderate cost in diversity (Table~\ref{tab:abl_fixed_set}).

\begin{table}[t]
\centering
\caption{\textbf{Stage~1 query schedule, initialization, and sources.} Evaluated on Wan2.1-1.3B at 4 NFE (VBench, five-seed means). Off-policy sources are obtained by noising data.}
\label{tab:abl_schedule}
\small
\renewcommand{\arraystretch}{0.84}
\setlength{\tabcolsep}{1.4pt}
\begin{tabular}{lccc}
\toprule
Query schedule & KD & Base model & KD, off-policy \\
\midrule
\rowcolor{gray!15} Curriculum + $\Delta\sigma$ (ours) & \textbf{85.22} & \textbf{84.23} & 83.91 \\
Uniform $t$ & 84.51 & 83.00 & \textbf{84.20} \\
$\Delta\sigma$ only & 82.08 & -- & -- \\
Curriculum only & 83.81 & -- & -- \\
\bottomrule
\end{tabular}
\vspace{-7pt}
\end{table}

\begin{table}[t]
\centering
\caption{\textbf{\piflow trained directly for 2 NFE.} Evaluated on Wan2.1-1.3B (VBench, five-seed means). From KD: 256 updates; from Stage~1: 512 updates with the Stage~2 optimizer. Stage~2 reaches 84.56.}
\label{tab:abl_direct2}
\vspace{-4pt}
\small
\renewcommand{\arraystretch}{0.84}
\begin{tabular}{lcc}
\toprule
Init & Curriculum + $\Delta\sigma$ & Uniform $t$ \\
\midrule
KD & 82.40 & 82.74 \\ 
Stage~1 & \textbf{82.89} & \textbf{83.17} \\ 
\bottomrule
\end{tabular}
\vspace{-7pt}
\end{table}

\begin{table}[t]
\centering
\caption{\textbf{Fixed-set design.} Evaluated on Wan2.1-1.3B at 2 NFE (VBench, five-seed means). All rows use 64 trajectories from Stage~1 with full-batch updates.}
\label{tab:abl_fixed_design}
\vspace{-4pt}
\small
\renewcommand{\arraystretch}{0.84}
\begin{tabular}{lc}
\toprule
Variant & VBench $\uparrow$ \\
\midrule
\rowcolor{gray!15} 64 matched prompt--noise pairs (ours) & \textbf{84.56} \\
\quad 1 prompt $\times$ 64 noises & 83.31 \\ 
\quad 64 prompts $\times$ 1 noise & 83.89 \\ 
\quad 8 prompts $\times$ 8 noises & 83.87 \\ 
\quad matching up to the midpoint only & 84.34 \\ 
\bottomrule
\end{tabular}
\vspace{-7pt}
\end{table}

\vspace{-5pt}
\subsection{Additional Ablations}
\label{app:ablation_extra}

Table~\ref{tab:abl_schedule} shows that the curriculum and $\Delta\sigma$ weighting help only together: each alone scores below uniform $t$ sampling. Using off-policy sources lowers VBench with both schedules, so we train on-policy from update 1. Table~\ref{tab:abl_direct2} shows that \piflow trained directly for 2 NFE stays below progressive \piflow across initializations and schedules. In Table~\ref{tab:abl_fixed_design}, 64 distinct prompts, each with its own noise, outperform the other fixed-set compositions, and matching $\pi^S$ across all remaining time steps outperforms matching it only up to the midpoint.

\vspace{-5pt}
\subsection{More Qualitative Results}
\label{app:gallery}

\begin{figure*}[p]
\centering
\includegraphics[width=0.94\textwidth]{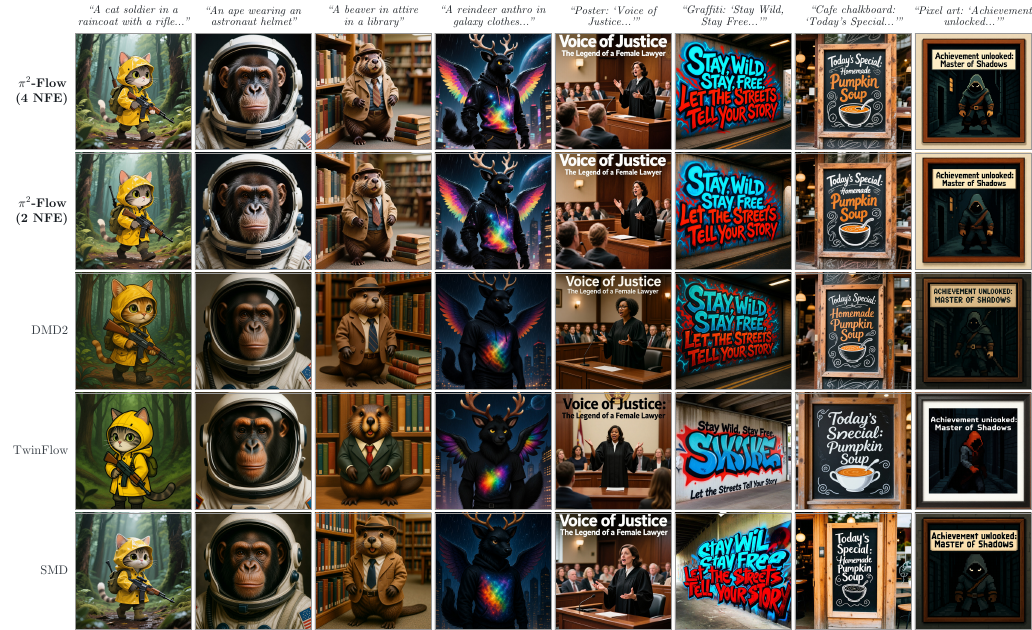}
\caption{\textbf{More qualitative comparisons on Qwen-Image (1/3).} \method at 4 and 2 NFE compared with 4-NFE baselines ($1024\times1024$). Prompts are shortened.}
\label{fig:gallery_t2i_1}
\end{figure*}

\begin{figure*}[p]
\centering
\includegraphics[width=0.94\textwidth]{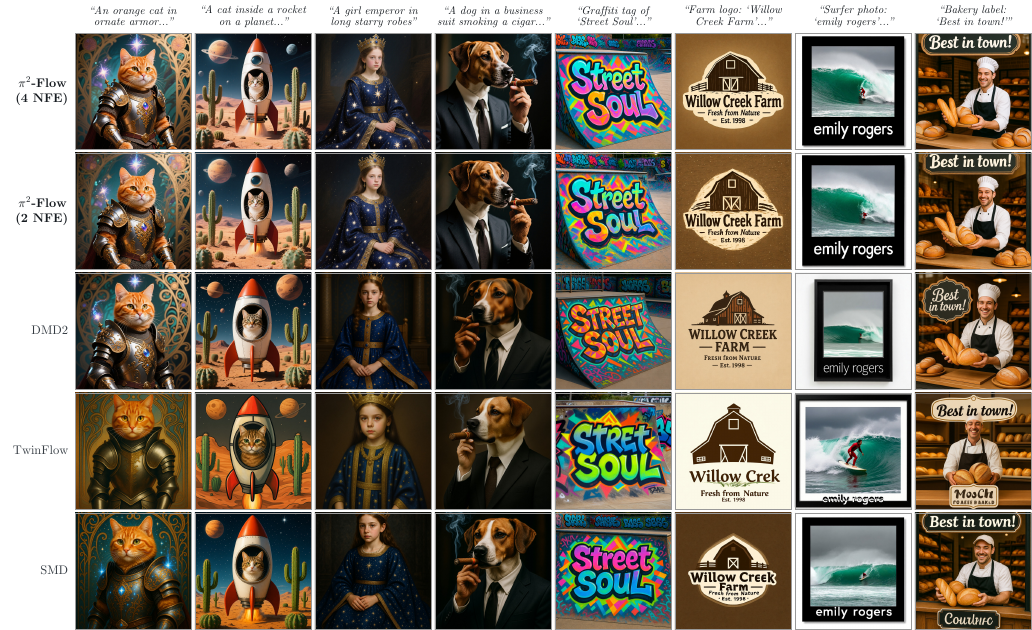}
\caption{\textbf{More qualitative comparisons on Qwen-Image (2/3).} \method at 4 and 2 NFE compared with 4-NFE baselines ($1024\times1024$). Prompts are shortened.}
\label{fig:gallery_t2i_2}
\end{figure*}

\begin{figure*}[p]
\centering
\includegraphics[width=0.94\textwidth]{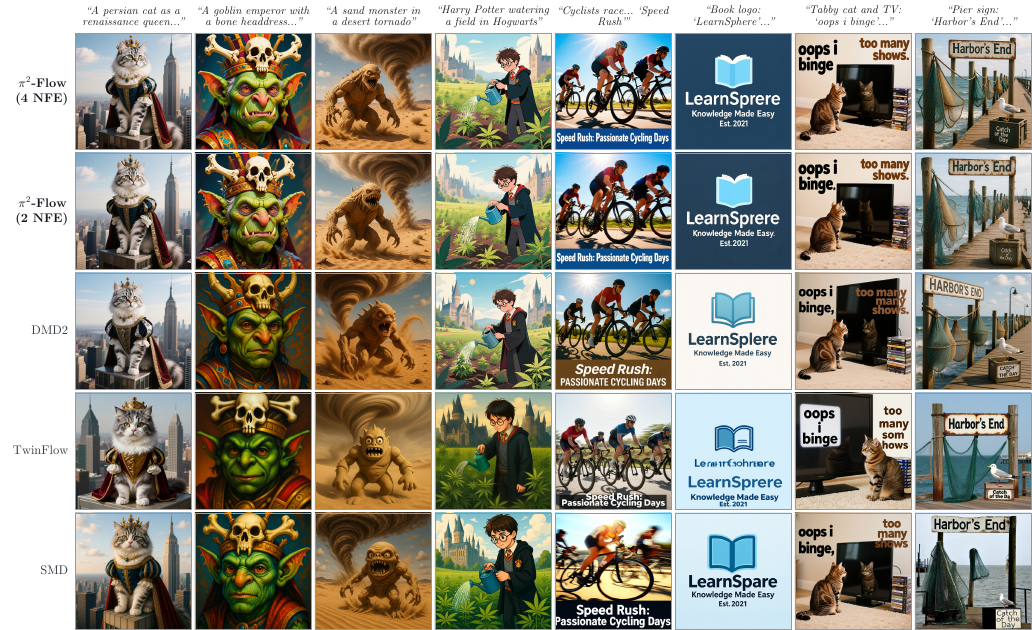}
\caption{\textbf{More qualitative comparisons on Qwen-Image (3/3).} \method at 4 and 2 NFE compared with 4-NFE baselines ($1024\times1024$). Prompts are shortened.}
\label{fig:gallery_t2i_3}
\end{figure*}

\begin{figure*}[p]
\centering
\includegraphics[width=0.94\textwidth]{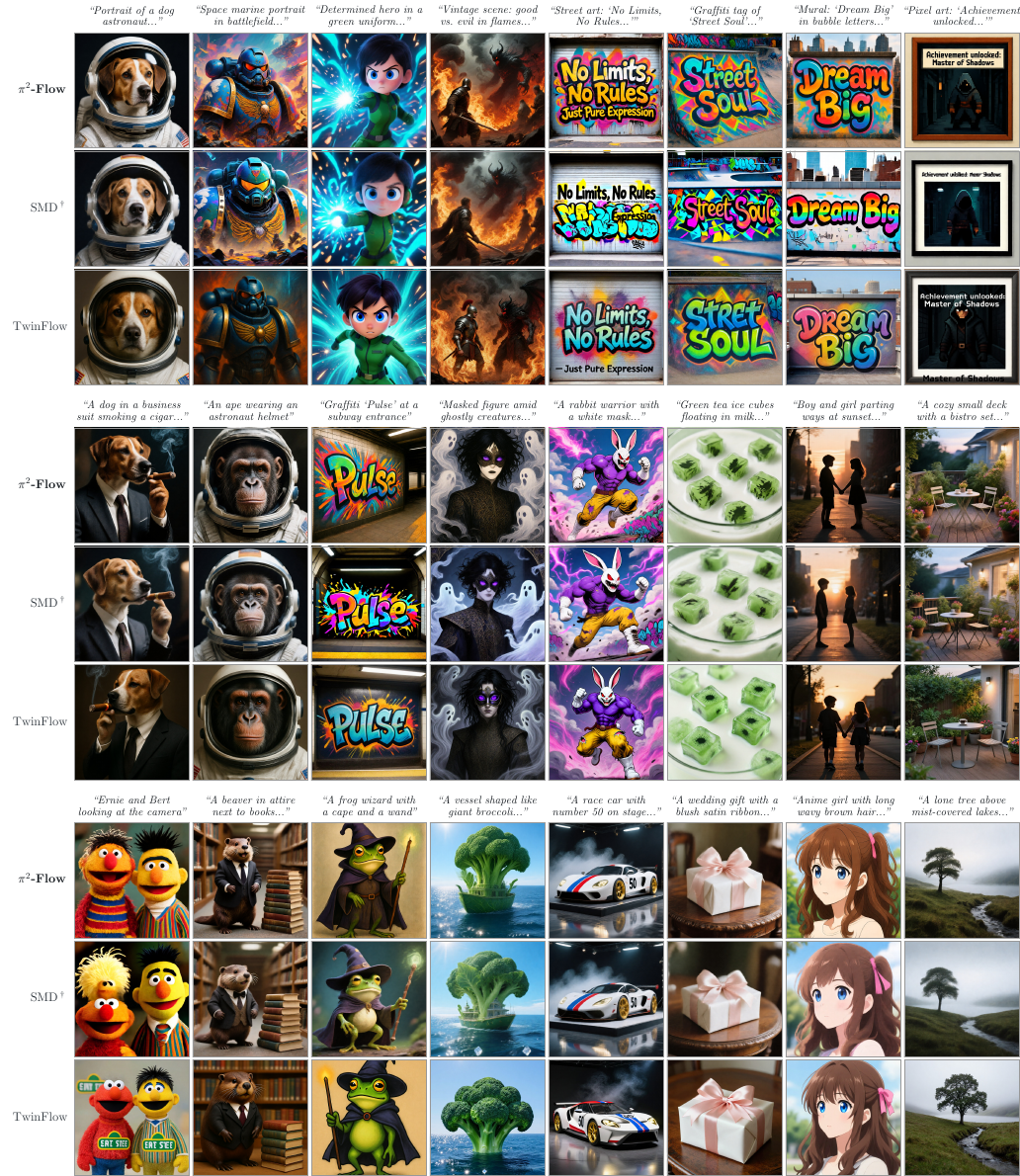}
\caption{\textbf{More qualitative comparisons on Qwen-Image at 1 NFE.} \method compared with 1-NFE baselines ($1024\times1024$). Prompts are shortened.}
\label{fig:gallery_t2i_1nfe}
\end{figure*}

\begin{figure*}[p]
\centering
\includegraphics[width=\textwidth,height=0.92\textheight,keepaspectratio]{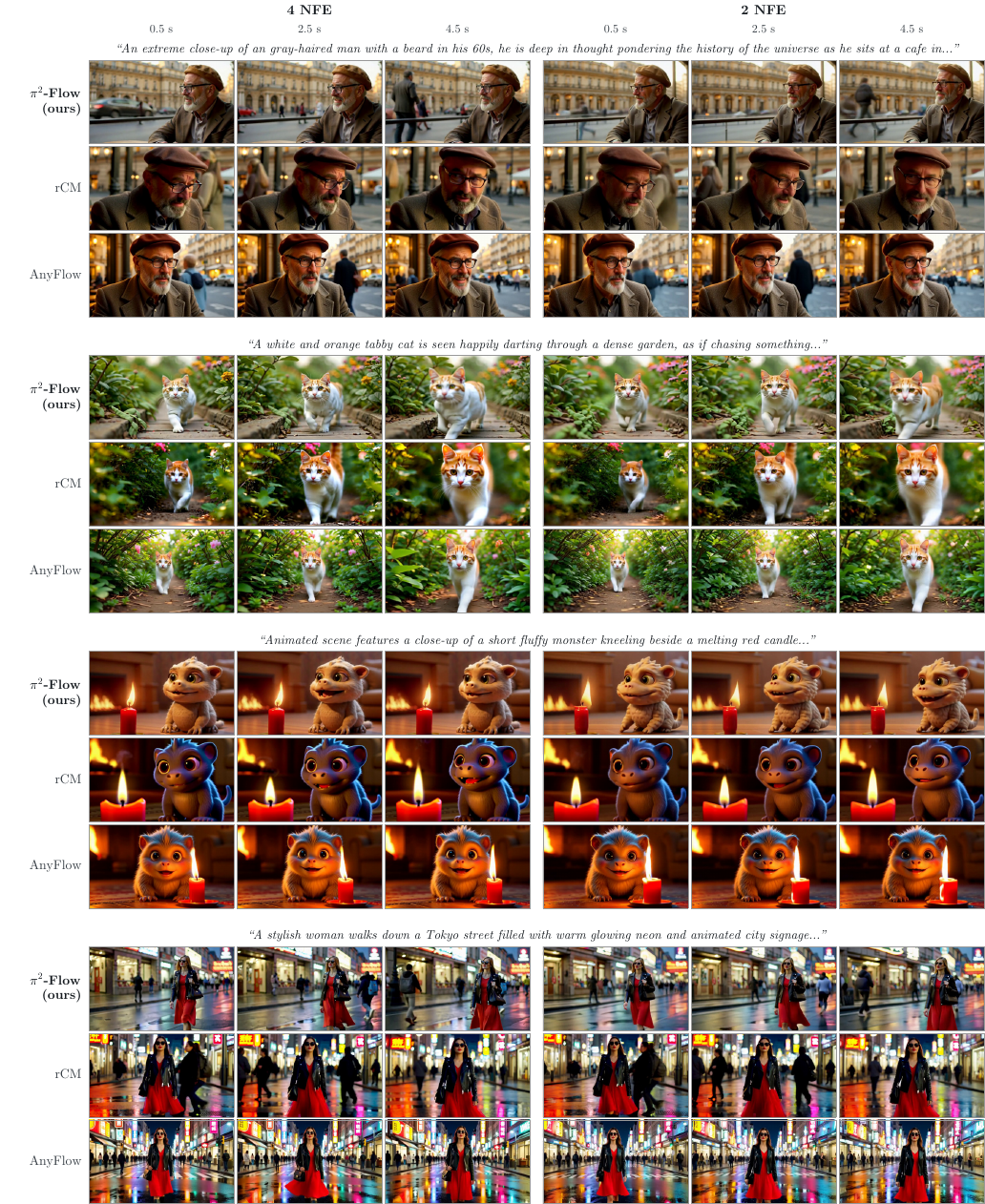}
\caption{\textbf{More qualitative comparisons on Wan2.1-1.3B (1/3).} Frames are shown at $t\in\{0.5,2.5,4.5\}$\,s. Prompts are shortened for display.}
\label{fig:gallery_quality_1}
\end{figure*}

\begin{figure*}[p]
\centering
\includegraphics[width=\textwidth,height=0.92\textheight,keepaspectratio]{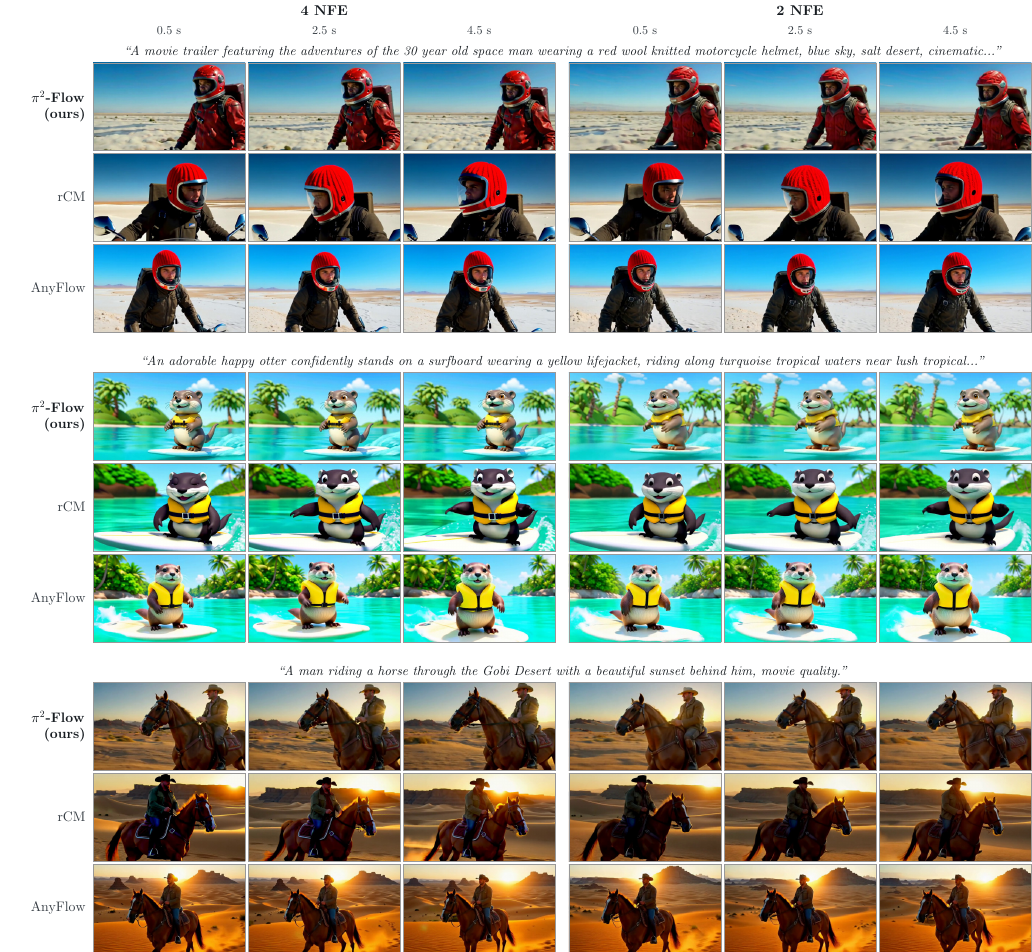}
\caption{\textbf{More qualitative comparisons on Wan2.1-1.3B (2/3).} Frames are shown at $t\in\{0.5,2.5,4.5\}$\,s. Prompts are shortened for display.}
\label{fig:gallery_quality_2}
\end{figure*}

\begin{figure*}[p]
\centering
\includegraphics[width=\textwidth,height=0.92\textheight,keepaspectratio]{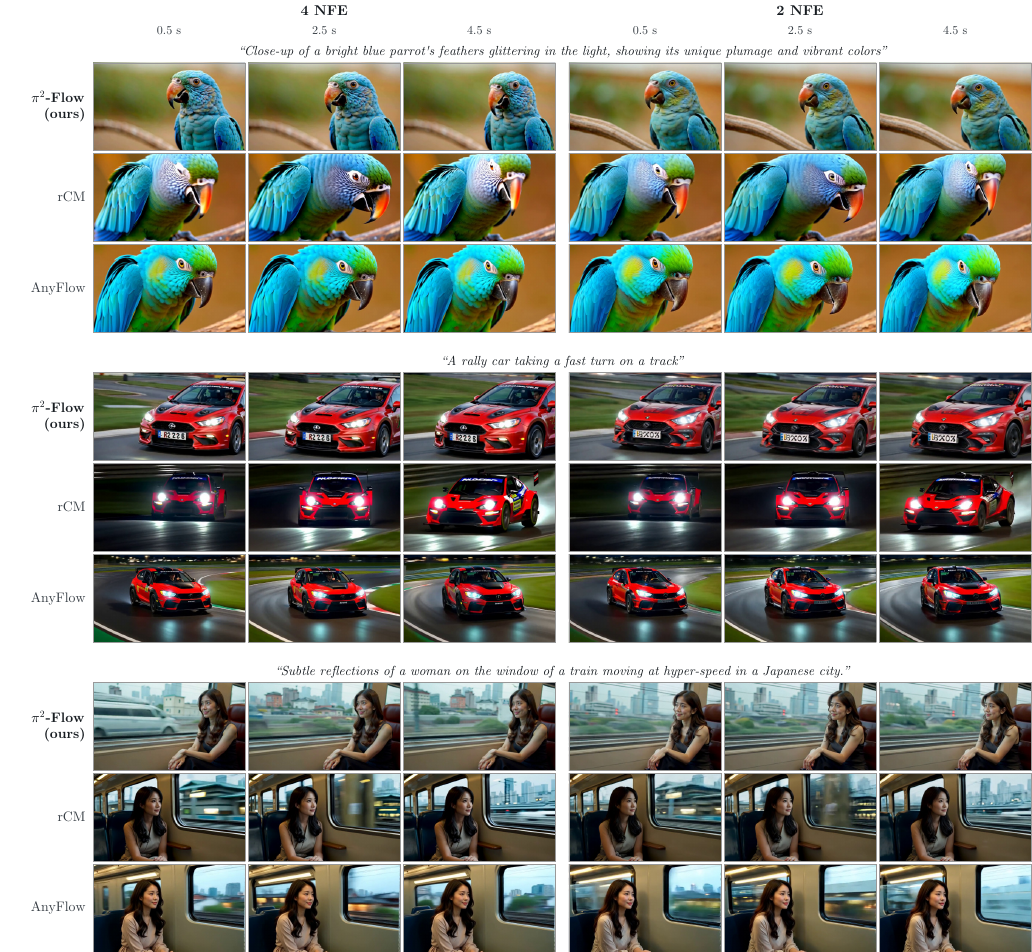}
\caption{\textbf{More qualitative comparisons on Wan2.1-1.3B (3/3).} Frames are shown at $t\in\{0.5,2.5,4.5\}$\,s. Prompts are shortened for display.}
\label{fig:gallery_quality_3}
\end{figure*}

\begin{figure*}[p]
\centering
\includegraphics[width=\textwidth,height=0.92\textheight,keepaspectratio]{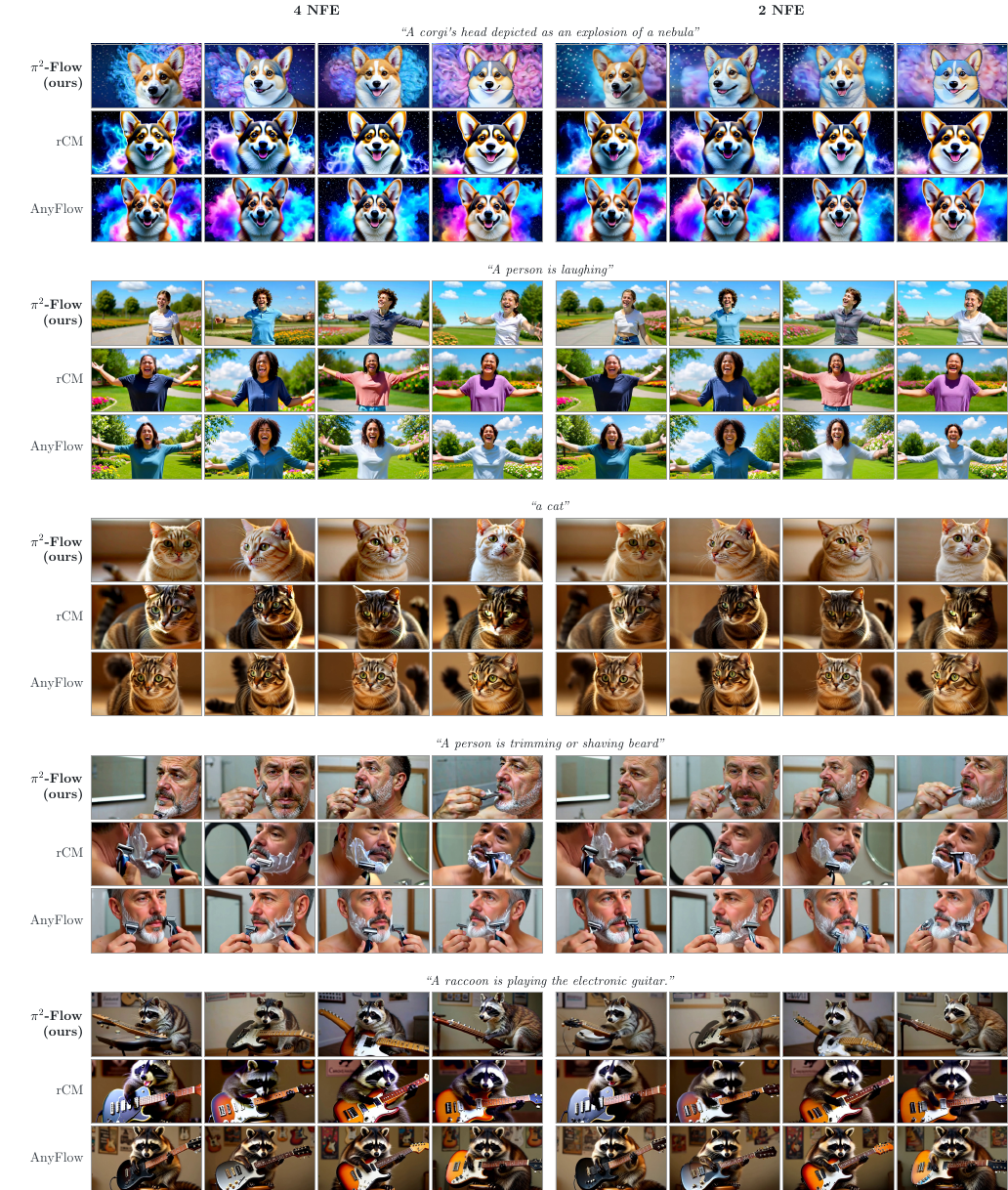}
\caption{\textbf{More diversity comparisons on Wan2.1-1.3B (1/2).} Each frame is taken at 2.5\,s from a video with a different seed.}
\label{fig:gallery_diversity_1}
\end{figure*}

\begin{figure*}[p]
\centering
\includegraphics[width=\textwidth,height=0.92\textheight,keepaspectratio]{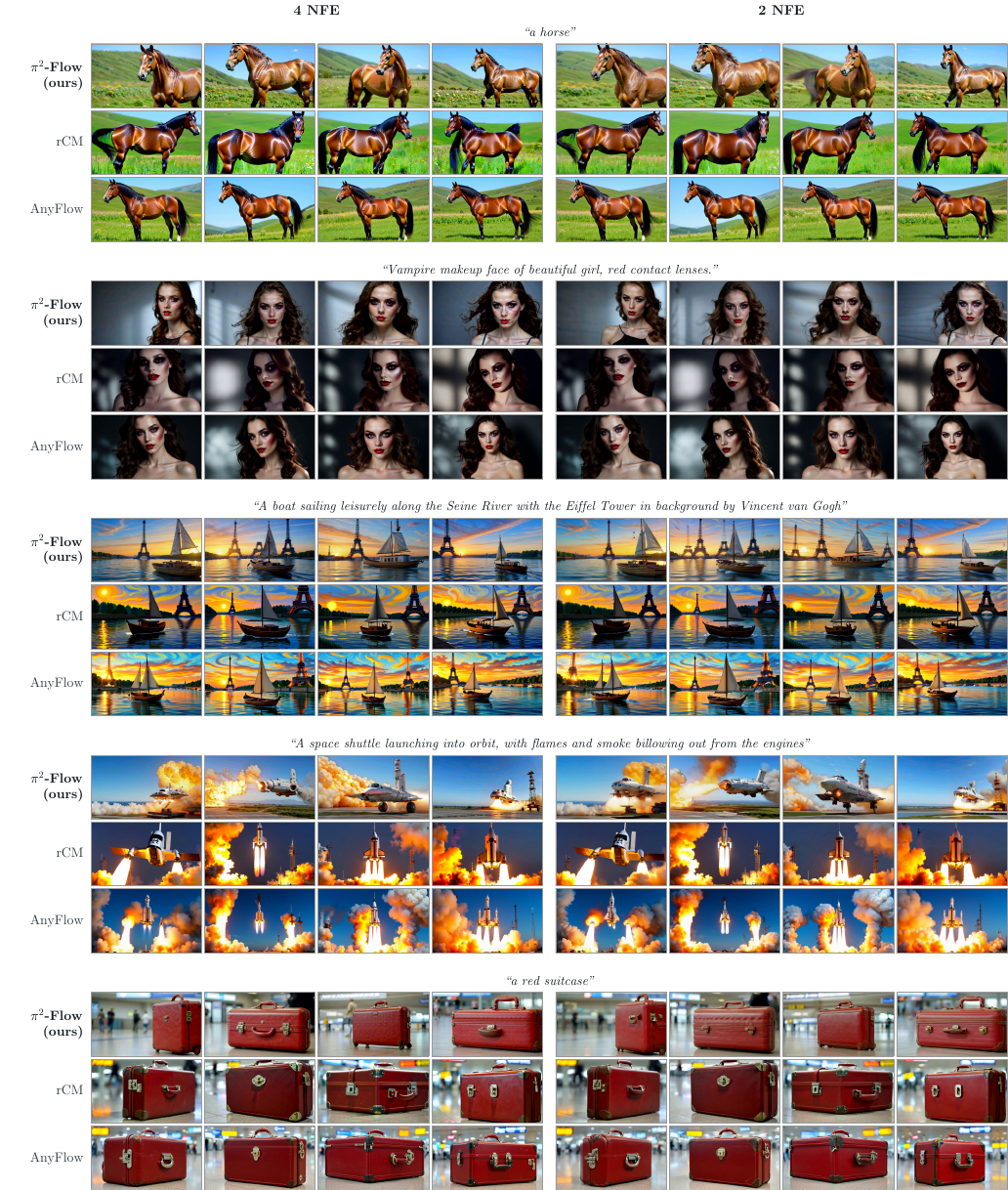}
\caption{\textbf{More diversity comparisons on Wan2.1-1.3B (2/2).} Each frame is taken at 2.5\,s from a video with a different seed.}
\label{fig:gallery_diversity_2}
\end{figure*}

Figures~\ref{fig:gallery_t2i_1}--\ref{fig:gallery_t2i_3} compare \method at 4 and 2 NFE with 4-NFE baselines on Qwen-Image, and Figure~\ref{fig:gallery_t2i_1nfe} shows 1-NFE comparisons. On Wan2.1-1.3B, Figures~\ref{fig:gallery_quality_1}--\ref{fig:gallery_quality_3} compare each method at 4 and 2 NFE, and Figures~\ref{fig:gallery_diversity_1} and~\ref{fig:gallery_diversity_2} show four seeds per prompt.

\clearpage

\end{document}